\documentclass[twoside,11pt]{article}

\usepackage{blindtext}

\usepackage[preprint]{jmlr2e}

\usepackage{xcolor}
\usepackage{amsmath}
\usepackage{comment,mathtools}
\usepackage{placeins}

\newcommand{\Dop}{\mathcal{D}}

\newcommand{\KL}{{\rm KL}}
\newcommand{\dcrit}{\delta_{\rm crit}}
\newcommand{\Rreg}{\mathcal{R}_n}
\DeclareMathOperator*{\argmin}{argmin}

\DeclareMathOperator{\ran}{ran}
\DeclareMathOperator{\dom}{dom}

\usepackage{lastpage}
\jmlrheading{23}{2022}{1-\pageref{LastPage}}{1/21; Revised 5/22}{9/22}{21-0000}{Author One and Author Two}

\ShortHeadings{When Does Physical Information Help Learning?}{Gogolashvili}
\firstpageno{1}

\begin{document}

\title{When Does Physical Information Help Learning?\\
Minimax Rates for Regression under an Approximate Physical Law}

\author{\name Davit Gogolashvili \email davit.gogolashvili@wias-berlin.de \\
       \addr Stochastic Algorithms and Nonparametric Statistics\\ Weierstrass Institute, Germany}

\editor{My editor}

\maketitle

\begin{abstract}
We consider the problem of estimating a regression function from the observations 
contaminated by random noise when the function satisfies a known linear physical law only 
approximately. Our estimator is based on physics-informed kernel ridge regression (PI-KRR),
where the squared residual of the law is added to the objective of kernel ridge regression. 
We derive non-asymptotic upper bounds for the expected squared prediction error of this estimator. When the 
kernel and the physical operator share an eigenbasis with paired polynomial spectra, matching lower
bounds show that suitably tuned PI-KRR attains the minimax rate. 
\end{abstract}


\setcounter{tocdepth}{2}
\tableofcontents

\section{Introduction}

Since the work of \citet{raissi2019physics} on physics-informed neural
networks (PINNs), physics-informed machine learning has developed into an
active field between machine learning and scientific computing. The main idea behind
PINNs or physics-informed machine learning in general is quite simple. If the quantity of 
interest is known to satisfy a physical law, such
as a conservation law or a diffusion or transport equation, this provides additional 
prior information to the downstream learning problem and that can be used to improve the prediction. It is typically incorporated 
into the optimization objective through the additional residual term that controls the violation of the physical law. 
The resulting estimator is then expected to be more accurate than a purely data-driven one, 
especially when the number of observations is small or the noise level is high. PINNs have been used for
forward and inverse problems in many areas of science and engineering
\citep{karniadakis2021physics}. 

However, in applications, the physical model only approximately describes the observed system. Its parameters or forcing terms may be given with some error, and it may omit relevant physical processes. A basic statistical question is then
when it is beneficial to incorporate a physical law, approximate or exact,
and how much it can improve prediction. We study this question for kernel
ridge regression (KRR) with a linear differential operator as the physical
law. The physics-informed KRR estimator (PI-KRR) adds the squared residual of
the law, with a penalty (or regularization) $\mu$, to the KRR objective, and we assume that the
regression function satisfies the law up to an error $\delta$ (see Section \ref{sec:law} for the precise definition), where
$\delta=0$ is an exact law and $\delta=\infty$ means no physical information.

\subsection{Main Results}
\label{sec:contributions}

Our main contributions are as follows. The minimax results assume Gaussian noise.
\begin{itemize}
\item We derive
non-asymptotic upper bounds on the expected prediction error of PI-KRR under
independent noise with bounded variance (Theorem \ref{thm:pikr}). When the kernel and the physical operator have a common
eigenbasis and paired polynomial spectra, we obtain explicit rates and we
show by proving matching minimax lower bounds that PI-KRR with a suitable
choice of the two penalty weights achieves the minimax optimal rate
(Corollary \ref{cor:polynomial-optimality}).
\item The most interesting part of our result is, perhaps not surprising, that
the benefit of the physical law in the objective depends on how much
regularity the law imposes compared to the smoothness which is already
assumed for the target. If the law imposes more regularity, then even a fixed physical
error $\delta>0$, i.e., a fixed bound on the residual of the law as in
\eqref{eq:law}, improves the convergence exponent. If it imposes less a
fixed $\delta$, it does not change the exponent at all, and an improvement is
possible only if $\delta=\delta_n$ decreases with the sample size at least
as fast as the threshold $\dcrit$ given explicitly in \eqref{eq:dcrit}.
So a physical equation can help for a given sample size without affecting the asymptotic rate.
\item For exact laws that admit more than one solution, the data are still
needed to identify the regression function among the solutions of the
equation. We show that if the solution space has finite dimension $k_0$, a
stabilized least-squares estimator attains the minimax rate $k_0\sigma^2/n$
for $n$ large enough (Corollary \ref{cor:exact-finite}). Moreover, for a
periodic first-derivative law PI-KRR with finite penalty weights attains
matching upper and lower bounds uniformly over $\delta\in[0,\infty]$, i.e.,
in the whole range from approximate to exact physics (Corollary
\ref{cor:regression}).
\end{itemize}

\subsection{Related Work}
\label{sec:pikm}

{\bf Regularization by differential operators.} The use of differential
operators for regularization has a long history in nonparametric regression,
starting at least from smoothing splines \citep{wahba1990spline}, where derivatives of the fitted
function are penalized. \citet{smola1998connection}
showed that the Green's functions of regularization operators are support
vector kernels with equivalent regularization properties.
\citet{heckman2000penalized} noted that spline smoothing implicitly relies on
a parametric model (the cubic smoothing spline penalty is zero for straight
lines) and studied penalized least squares with model-based penalties, which
vanish on a chosen parametric model. \citet{ramsay2007parameter} studied parameter estimation for nonlinear
differential equations from noisy data. They proposed a generalized smoothing approach combined with profiled estimation of the parameters of the equation. In
spatial regression with partial differential equation regularization, the
regularizing term involves a PDE that describes problem-specific information
about the phenomenon under study, see \citet{sangalli2021spatial} for a
review. \citet{arnone2022consistency} proved consistency of this estimator
and derived the dependence of its bias and variance on the sample size and
on the smoothing parameter, both for the infinite-dimensional problem and for
its finite element approximation.

{\bf Physics-informed kernel methods.} \citet{doumeche2024kernel} studied the statistical properties of physics-informed kernel ridge regression where  they showed
the minimax optimality of the physics-informed KRR over the Sobolev classes.
Fast methods for computing the estimator, based on Fourier approximations,
were proposed by \citet{doumeche2025pikl} and \citet{doumeche2025fast}.
\citet{bonapellissier2026piks} proved universal consistency for linear
differential constraints and universal kernels without assuming that the
target belongs to the RKHS, and derived finite-sample bounds under source
conditions. \citet{brogatmotte2026fast} added noisy observations of the
derivatives to the observations of the function and showed that, if the
number of these observations is large enough, the estimator attains the rate
obtained under the exact constraint.

Very recently, and independently of the present work,
\citet{doumeche2026minimax} studied minimax rates of \eqref{eq:pikr-plain}. 
They showed that for all linear PDEs the physical
information cannot improve the minimax rate over Sobolev classes if the
modeling error is above a threshold, and obtained matching upper bounds
for elliptic and hyperbolic PDEs with constant coefficients. In the case of polinomialy decaying spectra of the 
kernel and the physical operator, their threshold is of the same order as $\dcrit$ in \eqref{eq:dcrit}, and the rates
are also simmilar, except that our rates consider the source condition, that can impose more regularity
on the regression fuction and lead to faster rates. 
Also, in \citet{doumeche2026minimax}, no
boundary conditions are assumed, so that
under exact physics the minimax rate is the rate over a Sobolev class in
dimension $d-1$. In
our setting the boundary conditions are part of $\dom(\Dop)$, the nullspace
can be finite-dimensional and the rate tends to $k_0\sigma^2/n$ as
$\delta\to0$. Our analysis require a common eigenbasis, which is not
needed in \citet{doumeche2026minimax}.

{\bf Other physics-informed estimators.} There was also some work on
physics-informed learning outside of kernel methods.
\citet{marcondes2025complexity} considered linear models with $q$
parameters, for which the solutions of the physical equation form a subspace
of dimension $k<q$. It was shown there that adding the physical penalty with
a large enough weight improves the rate from $\sqrt{q/n}$ to $\sqrt{k/n}$,
which is the rate of least squares restricted to the solutions of the
equation and corresponds to the parametric term $k_0\sigma^2/n$ in our
bounds. The case of dependent data was studied by
\citet{scampicchio2026mixing}, where it was shown that a correct physical
prior gives the same improvement of the rate as for i.i.d. data.
\citet{koshizuka2025understanding} bounded the generalization error of
linear models in terms of the number of parameters which remain free after
imposing the physical constraint.

{\bf Gaussian processes.} Finally, in Bayesian aproaches
the physical law enters
through the prior \citep{raissi2017linear,langehegermann2021linearly,
harkonen2023gaussian} or through an additional likelihood
\citep{long2022autoip}, and the choice of the kernel and of the
regularization weights was considered by \citet{daniels2026uncertainty}.

\section{Learning with an Approximate Physical Law}
\label{sec:setting}

\paragraph{Notation.}
For a measure $\nu$, we denote by $\|f\|_\nu^2=\int |f|^2\,d\nu$ and
$\langle f,g\rangle_\nu=\int fg\,d\nu$ the norm and the inner product in
$L^2(X,\nu)$. For an operator $A$, we write $\dom(A)$, $\ran(A)$ and
$\ker(A)$ for its domain, range and kernel, respectively. We also use the
notation $a\vee b=\max(a,b)$ and
$a\wedge b=\min(a,b)$. We write $a\lesssim b$ if $a\le Cb$ for a constant
$C$, and on what $C$ may depend is said in each result, and $a\asymp b$ if
both $a\lesssim b$ and $b\lesssim a$. 

\subsection{The Regression Problem}
\label{sec:regression}

Let the input space $X\subset\mathbb R^d$ be a compact domain with Lipschitz boundary and assume that we observe noisy
values of an unknown regression function $f_\rho:X\to\mathbb R$:
\begin{equation}\label{eq:model}
 y_i=f_\rho(x_i)+\varepsilon_i,\qquad i=1,\dots,n,
\end{equation}
where the $x_i$'s are i.i.d. samples from the input distribution $\rho_X$ and the
$\varepsilon_i$'s are i.i.d. zero mean errors with variance at most
$\sigma^2$, independent of the $x_i$'s. The design distributtion setisfies the following assumption.
\begin{assumption}[Design]\label{ass:design}
The marginal distribution $\rho_X$ has a density $p$ with respect to the
Lebesgue measure on $X$ such that $0<p_{\min}\le p(x)\le p_{\max}<\infty$.
\end{assumption}

Under Assumption \ref{ass:design} we have
\[
 p_{\min}\|u\|_{L^2(dx)}^2\le\|u\|_{\rho_X}^2
 \le p_{\max}\|u\|_{L^2(dx)}^2.
\]
We need this since the residual of the physical law is measured in
$L^2(dx)$, while the prediction error is measured in $L^2(\rho_X)$.

\subsection{Kernel Ridge Regression}
\label{sec:prelim}

Let $K:X\times X\mapsto\mathbb R$ be a continuous, symmetric and positive
semidefinite kernel. Any such kernel is uniquely associated with a Hilbert
space $\mathcal H$ of functions on $X$, the RKHS of $K$. For $x\in X$ we
write $K_x\coloneqq K(\cdot,x)$, so that $f(x)=\langle f,K_x\rangle_{\mathcal H}$
for all $f\in\mathcal H$ (reproducing property). In what follows, we assume
that $K$ is bounded:
\begin{equation} \label{ass:bounded}
    \sup_{x\in X}K(x,x)\le\kappa.
\end{equation}
Without loss of generality, we assume that $\kappa=1$ (otherwise it is
enough to scale the kernel). The ordinary KRR estimator is defined as
\begin{equation} \label{eq:krr-baseline}
 \widehat f_\lambda
 =\argmin_{f\in\mathcal H}
 \left\{
   \frac1n\sum_{i=1}^n(f(x_i)-y_i)^2+\lambda\|f\|_{\mathcal H}^2
 \right\},
 \qquad \lambda>0.
\end{equation}
Let $\iota:\mathcal H\to L^2(X,\rho_X)$ be the inclusion and
$\iota^*:L^2(X,\rho_X)\to\mathcal H$ its adjoint. We define the
covariance operator $T\coloneqq\iota^*\iota$ on $\mathcal H$ and
the integral operator $L\coloneqq\iota\iota^*$ on $L^2(X,\rho_X)$ by
\begin{align} \label{eq:operators}
    Tf &\coloneqq \int K(\cdot,x')f(x')d\rho_X(x'), \qquad f\in\mathcal H,\\
    Lf &\coloneqq \int K(\cdot,x')f(x')d\rho_X(x'), \qquad f\in L^2(X,\rho_X).
    \notag
\end{align}
Since the kernel is bounded, the operators in \eqref{eq:operators} are positive and
trace class, $\|T\|\le\operatorname{Tr}(T)\le1$, and have the same nonzero
eigenvalues. Moreover, $\ran(L^{1/2})=\mathcal H$ up to the kernel of $L$, and we
have the isometry
$\|L^{-1/2}u\|_{\rho_X}=\|u\|_{\mathcal H}$ for
$u\in\mathcal H\cap\overline{\ran L}$.

Let $\mu_1\ge\mu_2\ge\cdots>0$ be the positive eigenvalues of $T$, counted with
geometric multiplicity. By the spectral theorem \citep[Theorem
A.5.13]{steinwart2008support}, there exists $(e_i)_{i\ge1}\subset\mathcal H$
such that $(\mu_i^{1/2}e_i)_{i\ge1}$ is orthonormal in $\mathcal H$,
$(e_i)_{i\ge1}$ is orthonormal in $L^2(X,\rho_X)$, and
\begin{equation} \label{eq:spectral}
    Tf = \sum_{i\ge1}\mu_i \left<f,\mu_i^{1/2}e_i\right>_{\mathcal H}\mu_i^{1/2}e_i,
    \qquad
    L = \sum_{i\ge1}\mu_i\left<\cdot,e_i\right>_{\rho_X}e_i .
\end{equation}
For $r>0$, define
$L^rf\coloneqq\sum_{i\ge1}\mu_i^r\langle f,e_i\rangle_{\rho_X}e_i$, and let
$L^{-r}$ denote the inverse on $\overline{\ran L}$, with domain
$\dom(L^{-r})=\ran(L^r)$. The inverse is generally unbounded.

\subsection{Physics-Informed Kernel Ridge Regression}
\label{sec:law}

A linear physical law is a relation of the form
\[
    \Dop f_\rho=h,
\]
where $\Dop$ is a known linear differential operator and $h$ is a known forcing
term. Here $\Dop:\dom(\Dop)\subseteq L^2(X,\rho_X)\to\mathbb G$,
where $\mathbb G=L^2(X,dx)$ for a scalar law and may be
vector-valued for a system of equations. Typical examples are the Laplace operator $\Dop=\Delta$ with $h=0$, the
heat operator $\Dop=\partial_t-\kappa\Delta_x$ with known diffusivity
$\kappa$ on a space-time domain, the transport operator
$\Dop=\partial_t+w\cdot\nabla_x$ with a known velocity field $w$, and
$\Dop=\nabla$ with a known gradient field $h$. In all these examples the
target is scalar, and vector-valued targets such as divergence-free fields
are not considered here.

Recall that we assume
\begin{equation} \label{eq:law}
    \|\Dop f_\rho - h\|_{\mathbb G} \le \delta
\end{equation}
for some $\delta\in[0,\infty]$, where $\delta$ may depend on $n$ (see the
discussion after Corollary \ref{cor:polynomial-optimality}).

We will use the following assumption on the physical operator $\Dop$.

\begin{assumption}[Physical operator]\label{ass:operator}
The operator $\Dop$ is closed and densely defined, and a solution $f_h$ of
$\Dop f_h=h$ is known.
\end{assumption}

The known boundary or initial values of $f_\rho$ are put into $f_h$. For
example, if $f_\rho=g$ on $\partial X$ with a known function $g$, we take
$f_h$ with $f_h=g$ on $\partial X$, and the functions in $\dom(\Dop)$
satisfy $u=0$ on $\partial X$. Then the solutions of $\Dop f=h$ with the
same boundary values as $f_\rho$ are given by $f_h+\ker\Dop$, where
\[
 \ker\Dop\coloneqq\{v\in\dom(\Dop):\Dop v=0\}.
\]
For the heat equation with zero initial and boundary values we have
$\ker\Dop=\{0\}$. Indeed, every $v\in\ker\Dop$ satisfies $v(0)=0$ and
$\frac{d}{dt}\|v(t)\|_2^2=-2\kappa\|\nabla_xv(t)\|_2^2\le0$.

The physics-informed KRR 
estimator is defined as follows:
\begin{equation} \label{eq:pikr-plain}
 \widehat f_{\lambda,\mu}
 =\argmin_{f\in\mathcal H\cap\dom(\Dop)}
 \left\{
   \frac1n\sum_{i=1}^n(f(x_i)-y_i)^2
   +\lambda\|f\|_{\mathcal H}^2
   +\mu\|\Dop f-h\|_{\mathbb G}^2
 \right\},
 \qquad \lambda>0,\quad\mu>0,
\end{equation}
where the additional regularization parameter $\mu$ controls the cost of violating the equation. The
minimization is over $\mathcal H\cap\dom(\Dop)$ since the physical penalty
is not defined outside of $\dom(\Dop)$. If $\mu=0$ we drop both the penalty
and the domain restriction and set
$\widehat f_{\lambda,0}\coloneqq\widehat f_\lambda$, where
$\widehat f_\lambda$ is the KRR estimator \eqref{eq:krr-baseline}.

It is convenient to consider homogenous laws. Let $f_h$ be the particular solution assumed to be known from 
Assumption \ref{ass:operator}. Let
\begin{equation} \label{eq:centering}
    u_\rho \coloneqq f_\rho - f_h,
    \qquad
    \widetilde y_i \coloneqq y_i - f_h(x_i).
\end{equation}
Then the model becomes $\widetilde y_i = u_\rho(x_i) + \varepsilon_i$, with
$\|\Dop u_\rho\|_{\mathbb G} \le \delta$, and $\widehat f = \widehat u + f_h$
has the same prediction error as $\widehat u$. We analyze the estimator
\begin{equation}\label{eq:pikr-centered}
 \widehat u_{\lambda,\mu}
 =\argmin_{u\in\mathcal H\cap\dom(\Dop)}
 \left\{
   \frac1n\sum_{i=1}^n(u(x_i)-\widetilde y_i)^2
   +\lambda\|u\|_{\mathcal H}^2
   +\mu\|\Dop u\|_{\mathbb G}^2
 \right\},
 \qquad \lambda>0,\quad\mu>0,
\end{equation}
with $\widehat u_{\lambda,0}$ the minimizer of the empirical loss plus
$\lambda\|u\|_{\mathcal H}^2$ over $u\in\mathcal H$. Note that the kernel
penalty in \eqref{eq:pikr-centered} written in terms of the original
function is $\|f-f_h\|_{\mathcal H}^2$ and not $\|f\|_{\mathcal H}^2$ as in
\eqref{eq:pikr-plain}. So the two estimators are in general different,
and the smoothness assumption that we introduce below concerns
$f_\rho-f_h$.

Following \citet{smola1998connection} and \citet{doumeche2024kernel}, we can
combine the two penalty terms in \eqref{eq:pikr-centered} into one RKHS norm. To this end, we define a new RKHS 
\[
\mathcal H_\beta \coloneqq \mathcal H\cap\dom(\Dop) , \quad \beta = \mu/\lambda > 0,
\] 
equipped with the inner product 
\[
 \langle u,v\rangle_{\mathcal H_\beta}
   \coloneqq \langle u,v\rangle_{\mathcal H}
      +\beta\langle\Dop u,\Dop v\rangle_{\mathbb G},
 \qquad u,v\in\mathcal H_\beta 
\]
Clearly, $\mathcal H_\beta\hookrightarrow\mathcal H$. Moreover,
$\mathcal H_\beta$ is a Hilbert space since $\Dop$ is closed and
$\mathcal H\hookrightarrow L^2(\rho_X)$, see
\citet[Section III.5.2]{kato1995perturbation}. Note  that for $\beta=0$ we 
set $\mathcal H_0\coloneqq\mathcal H$. Since
\[
 \lambda\|u\|_{\mathcal H_\beta}^2
 =\lambda\|u\|_{\mathcal H}^2+\mu\|\Dop u\|_{\mathbb G}^2
\]
we see that PI-KRR \eqref{eq:pikr-centered} is ordinary KRR in $\mathcal H_\beta$. Using the
inequality
\[
 |u(x)|\le\sqrt{K(x,x)}\|u\|_{\mathcal H}
 \le\|u\|_{\mathcal H_\beta}
\]
we get that $\mathcal H_\beta$ is an RKHS with kernel $K_\beta$ such that
$K_\beta(x,x)\le K(x,x)\le1$, and $K_0=K$ for $\beta=0$. We assume
the usual measurability of these kernels.

Let $\iota_\beta:\mathcal H_\beta\to L^2(\rho_X)$ be the inclusion, and let
$T_\beta=\iota_\beta^*\iota_\beta$ and $L_\beta=\iota_\beta\iota_\beta^*$. We
equip $\mathbb R^n$ with the inner product $n^{-1}\sum_i a_i b_i$, so that
the sampling operator $S_{\mathbf x,\beta}$ satisfies
\[
 S_{\mathbf x,\beta}^*\widetilde{\mathbf y}
   =\frac1n\sum_i\widetilde y_i K_{\beta,x_i},
 \qquad T_{\mathbf x,\beta}=S_{\mathbf x,\beta}^*S_{\mathbf x,\beta}.
\]
It is easy to see that for $\lambda>0$ the solution of
\eqref{eq:pikr-centered} is unique and given by
\begin{equation} \label{eq:pikr-empirical}
 \widehat u_{\lambda,\mu}
 =(T_{\mathbf x,\beta}+\lambda I)^{-1}
      S_{\mathbf x,\beta}^*\widetilde{\mathbf y}.
\end{equation}

\subsection{Source Condition and Hypothesis Class}
\label{sec:class}

In what follows, we work with the centred target $u$, which satisfies
$\|\Dop u\|_{\mathbb G}\le\delta$. 

\begin{assumption}[Source condition]\label{ass:source}
The centered target has the form $u=L^rg$ with $\|g\|_{\rho_X}\le R$.
For the PI-KRR upper bounds we will assume that $r\in[1/2,1]$.
\end{assumption}

This is the standard source condition
\citep{smale2007learning,de2005model,caponnetto2007optimal}, equivalently
$\|L^{-r}u\|_{\rho_X}\le R$. For $r=1/2$ it is just a bound on the RKHS norm,
and bigger $r$ means smoother $u_\rho=f_\rho-f_h$. The condition
$r\ge1/2$ ensures $u\in\mathcal H$, while $r\le1$ is due to the saturation
of Tikhonov regularization, whose residual filter satisfies
\[
 \sup_{0<t\le1}\frac{\lambda t^r}{t+\lambda}
 \lesssim \lambda^{\min\{r,1\}}.
\]
Hence for $r>1$ the squared bias remains of order $\lambda^2$. Higher
source smoothnes can be used by other spectral methods, for example, by
iterated Tikhonov regularization or spectral cut-off
\citep{lin2020optimal}. We note that the target class and the spectral lower
bounds below are defined for all $r>0$.

Since $\Dop u$ is defined only for $u\in\dom(\Dop)$, we put
$\mathcal Q=\ran(L^r)\cap\dom(\Dop)$ and, for $r>0$, $R>0$ and
$0\le\delta<\infty$, consider the class
\begin{equation} \label{eq:class}
 \mathcal F_r(R,\delta)
 \coloneqq
 \left\{u\in\mathcal Q:
   \|L^{-r}u\|_{\rho_X}\le R,
   \quad \|\Dop u\|_{\mathbb G}\le\delta
 \right\}.
\end{equation}
For $\delta=\infty$ there is no physical information, and we define
$\mathcal F_r(R,\infty)$ as the source ball
\[
 \mathcal F_r(R,\infty)
 \coloneqq
 \left\{u\in\ran(L^r):\|L^{-r}u\|_{\rho_X}\le R\right\}.
\]
For $\delta=0$, the class $\mathcal F_r(R,0)$ consists of the exact
solutions $u\in\ker\Dop$ in the source ball.

Both constraints in \eqref{eq:class} are quadratic, so up to a constant the
class is an ellipsoid. Adding up both constrains, we define on
$\mathcal Q$, for $0<\delta<\infty$, the form
\begin{equation} \label{eq:form}
    \mathfrak{q}_{R,\delta}[u]
    \coloneqq
    \frac{\|L^{-r}u\|^2_{\rho_X}}{R^2}
    + \frac{\|\Dop u\|^2_{\mathbb{G}}}{\delta^2}
\end{equation}
(for $\delta=\infty$, only the source term with domain $\ran(L^r)$), and
the ellipsoid
\begin{equation} \label{eq:ellipsoid}
 \mathcal E_{R,\delta}
 :=\{u\in\dom(\mathfrak q_{R,\delta}):
       \mathfrak q_{R,\delta}[u]\le1\}.
\end{equation}
If the sum in \eqref{eq:form} is not greater than one then each of
the two terms is not greater than one, and conversely, if both terms are at
most one, their sum is at most two. Hence
\begin{equation} \label{eq:sandwich}
 \mathcal E_{R,\delta}\subseteq\mathcal F_r(R,\delta)
 \subseteq\sqrt2\,\mathcal E_{R,\delta},
\end{equation}
and $\mathcal E_{R,\infty}=\mathcal F_r(R,\infty)$. For $\delta=0$ the form
is not defined, and this case is treated separately in Section
\ref{sec:nullspace}.

The domain of the form \eqref{eq:form} is
$\mathcal Q=\dom(L^{-r})\cap\dom(\Dop)$, and we need it to be large enough.

\begin{assumption}[Compatibility]\label{ass:compat}
The space $\mathcal Q$ is dense in $L^2(X,\rho_X)$.
For the exact-physics results, we assume in addition that
$\mathcal Q\cap\ker\Dop$ is dense in $\ker\Dop$.
\end{assumption}

The first condition means that the form \eqref{eq:form} is densely
defined, we need it in Section \ref{sec:spectral-lower} to represent both
constraints by one self-adjoint operator $Q_{R,\delta}$ on $L^2(\rho_X)$.
It holds, for example, if both $\ran(L^r)$ and $\dom(\Dop)$ contain
$C_c^\infty(X)$. The second one is used only for $\delta=0$ in Section
\ref{sec:nullspace}, and it is trivialy satisfied if $\ker\Dop$ is
finite-dimensional and contained in $\ran(L^r)$.

\section{Prediction Bounds and Convergence Rates}
\label{sec:generalization}
\label{sec:optimality}

In this section we bound the risk of PI-KRR on $\mathcal F_r(R,\delta)$ for
$r\in[1/2,1]$. Theorem \ref{thm:pikr} bounds it for general operators by the
approximation error and the effective dimension of $\mathcal H_\beta$. Under
common eigenbasis both quantities can be computed explicitely (Corollary
\ref{cor:commuting-upper}), and for polynomial spectra a suitable choice of
$\lambda$ and $\mu$ gives the rates in Corollary \ref{cor:plain-polynomial}.

\subsection{A General Prediction Bound}
\label{sec:general-upper}

\paragraph{Population solution and effective dimension.}
Fix $\lambda>0$ and $\mu\ge0$, and put $\beta=\mu/\lambda$. For
$u\in\mathcal F_r(R,\delta)$ we denote by $u_{\lambda,\mu}$ the population
version of the estimator,
\begin{equation} \label{eq:pikr-population}
 u_{\lambda,\mu}
 =\argmin_{w\in\mathcal H_\beta}
   \{\|w-u\|_{\rho_X}^2+\lambda\|w\|_{\mathcal H_\beta}^2\}
 =(T_\beta+\lambda I)^{-1}\iota_\beta^*u ,
\end{equation}
and we have $\iota_\beta u_{\lambda,\mu}=L_\beta(L_\beta+\lambda I)^{-1}u$.
Next, we introduce the {\em effective dimension} $N_{\lambda,\mu}$, see
\citet{caponnetto2007optimal}, and the {\em maximal leverage}
$\ell_{\lambda,\mu}$:
\begin{align}
 N_{\lambda,\mu}
 &=\operatorname{Tr}[T_\beta(T_\beta+\lambda I)^{-1}],\qquad
 \ell_{\lambda,\mu}
 =\mathop{\rm ess\,sup}_{x\sim\rho_X}
   \|(T_\beta+\lambda I)^{-1/2}K_{\beta,x}\|_{\mathcal H_\beta}^2 .
 \label{eq:effdim-joint}
\end{align}

The following theorem gives a bound on the prediction error of PI-KRR.

\begin{theorem}
\label{thm:pikr}
Let $K(x,x)\le1$ and let Assumptions
\ref{ass:design}--\ref{ass:compat} hold with $r\in[1/2,1]$.
Assume that the noise variables are i.i.d., centred, independent of the
inputs, and have variance at most $\sigma^2$.
Fix deterministic $\lambda>0,\mu\ge0$, with $\mu=0$ when $\delta=\infty$,
and suppose that
\begin{equation} \label{eq:plain-stability}
 n\ge C_0\max\left\{1,\,
 \ell_{\lambda,\mu}\log(e+\lambda^{-1})\right\},
\end{equation}
where $C_0$ is a sufficiently large universal constant. Then, for every
$u\in\mathcal F_r(R,\delta)$, the centered estimator
\eqref{eq:pikr-empirical} satisfies
\begin{equation} \label{eq:thm3}
 \mathbb E_u\|\widehat u_{\lambda,\mu}-u\|_{\rho_X}^2
 \le 4\|u_{\lambda,\mu}-u\|_{\rho_X}^2
      +\frac{17\sigma^2N_{\lambda,\mu}}n ,
\end{equation}
where the expectation is over the regression sample $(x_i,y_i)_{i=1}^n$
with target $u$ and the given noise law.
\end{theorem}

The proof of Theorem \ref{thm:pikr} is given in Appendix \ref{app:upper}. The bound \eqref{eq:thm3} has the familiar bias--variance form. The first
term on the right-hand side of \eqref{eq:thm3} is the approximation error of
the population solution, and it is due to regularization. The second term
of the order $\sigma^2N_{\lambda,\mu}/n$ comes from the observation noise.
For $\mu=0$ we recover the usual bound for KRR, cf.
\citet[Theorem 4]{caponnetto2007optimal} and
\citet[Theorem 16]{fischer2020sobolev}. Note, however, that these results
hold with high probability over the sample while \eqref{eq:thm3} is a bound
in expectation.

It is interesting to compare Theorem \ref{thm:pikr} with
\citet[Theorem 4.3]{doumeche2024kernel}, where a bound on the expected
prediction error was obtained for a Sobolev penalty combined with a linear
differential penalty. Their bound has the same effective dimension term and
a physical error term, but it holds up to a factor $(\log n)^2$ and requires
Bernstein-type moment conditions on the noise, while in Theorem
\ref{thm:pikr} we only assume that the variance of the noise is bounded.

\subsection{An Explicit Bound under a Common Eigenbasis}
\label{sec:commuting-upper}

To get a better quantitative bounds in Theorem \ref{thm:pikr}, we need to bound the approximation error
$\|u_{\lambda,\mu}-u\|_{\rho_X}^2$ and the effective dimension $N_{\lambda,\mu}$ that remains abstract in the general case. 
For the approximation error, we can envoke the sourse condition in Assumption \ref{ass:source} that leads to the standard, polynomial in the regularization
bound (see Lemma \ref{lem:biasvar}).
For the effective dimension, we make the following assumption on the kernel and the physical operator.

\begin{assumption}[Common eigenbasis] \label{ass:commuting}
The operators $L$ and $A_{\Dop}=\Dop^*\Dop$ have a common orthonormal eigenbasis
$(e_j)_{j\ge1}$ of $L^2(X,\rho_X)$ such that
$$
Le_j = \mu_j e_j,
\qquad
A_{\Dop}e_j = \gamma_j e_j ,
$$
with $\mu_j>0$ and $\gamma_j\ge0$.
\end{assumption}

\begin{corollary}[Explicit prediction bound]\label{cor:commuting-upper}
Under the hypotheses of Theorem \ref{thm:pikr} and Assumption
\ref{ass:commuting},
\begin{equation} \label{eq:plain-rate}
 \sup_{u\in\mathcal F_r(R,\delta)}
 \mathbb E_u\|\widehat u_{\lambda,\mu}-u\|_{\rho_X}^2
 \le 8R^2\lambda^{2r}+2\mu\delta^2+
 \frac{17\sigma^2}{n}\sum_j\frac{1}{1+\lambda/\mu_j+\mu\gamma_j},
\end{equation}
where we use the convention $0\cdot\infty=0$.
\end{corollary}

The proof of Corollary \ref{cor:commuting-upper} is based on Theorem
\ref{thm:pikr} and Lemma \ref{lem:biasvar}. Note that the sum in
\eqref{eq:plain-rate} is the spectral representation of the efective dimension $N_{\lambda,\mu}$. Bigger $\mu$ makes
the terms with large $\gamma_j$ small and reduces the variance, but the
price to pay is a larger bias term $2\mu\delta^2$.

\subsection{Polynomial Spectra and Convergence Rates}
\label{sec:polynomial-upper}

Explicite rates of convergence can be obtained when the kernel
eigenvalues decay polynomially and the positive physical eigenvalues grow
polynomially.

\begin{assumption}[Polynomial joint spectrum]\label{ass:polyspec}
Under Assumption \ref{ass:commuting}, index the common eigenpairs on
$\ker(\Dop)^\perp$ within that subspace, and suppose that, for some
$0<s<1$ and $a>0$,
\begin{equation}\label{eq:polyspec}
 \mu_j\asymp j^{-1/s},\qquad
 \gamma_j\asymp j^{2a/s}.
\end{equation}
\end{assumption}

For a Sobolev RKHS, norm-equivalent to $H^\eta(X)$ with $\eta>d/2$ on a
smooth bounded domain $X\subset\mathbb R^d$, one has
$\mu_j\asymp j^{-2\eta/d}$ under Assumption \ref{ass:design}
\citep[Section 4]{fischer2020sobolev}, i.e., $s=d/(2\eta)$. For instance,
$s=d/(2\nu+d)$ for a Mat\'ern kernel with parameter $\nu>0$ and fixed length
scale, whose RKHS is $H^{\nu+d/2}(X)$ with equivalent norms
\citep[Section 2]{rieger2009deterministic}.

Note that both relations in \eqref{eq:polyspec} refer to the same
eigenfunctions $e_j$, since the bound \eqref{eq:plain-rate} depends on the
pairs $(\mu_j,\gamma_j)$ and not only on the two spectra. We denote by
$k_0=\dim\ker\Dop\in\{0,1,\dots,\infty\}$ the dimension of the nullspace.
The physical penalty vanishes on $\ker\Dop$, and if $k_0<\infty$, the $k_0$
coefficients in the nullspace contribute the term $k_0\sigma^2/n$ to the
bounds below. In the next two examples, the exponent $a$ is related to the
order of the differential operator.

\begin{example}[Elliptic physical laws]
\label{ex:elliptic-polyspec}
Let $X$ be a smooth bounded domain with uniform design, and let $\Dop$ be an
elliptic differential operator of order $\alpha>0$ with boundary conditions
such that $A_{\Dop}=\Dop^*\Dop$ is a nonnegative self-adjoint elliptic
realization with compact resolvent and finite-dimensional kernel. By the
Weyl asymptotics (see, e.g., \citet{rivera2022weyl}) we have on the
orthogonal complement of nullspace
\begin{equation} \label{eq:elliptic-gamma}
 \gamma_j\asymp j^{2\alpha/d}.
\end{equation}
Assumption \ref{ass:commuting} holds, for example, for the kernel with
integral operator
\[
 L=c\,(I+A_{\Dop})^{-\eta/\alpha},\qquad \eta>d/2,
\]
where $c>0$ is a constant. Since $\ran(L^{1/2})=\mathcal H$, we have
$\mathcal H=\dom((I+A_{\Dop})^{\eta/(2\alpha)})\subset H^\eta(X)$ and
\[
 \mu_j=c(1+\gamma_j)^{-\eta/\alpha}
       \asymp j^{-2\eta/d}.
\]
Therefore, Assumption \ref{ass:polyspec} holds with
\[
 s=\frac{d}{2\eta},\qquad a=\frac{\alpha}{2\eta}.
\]

Let now $B=-\Delta$ with Dirichlet or Neumann boundary conditions and
$L=c(I+B)^{-\eta}$. For the law $\Dop=\nabla$ we have
$\|\nabla u\|_{L^2(dx)}^2=|X|\langle Bu,u\rangle_{\rho_X}$, since
$d\rho_X=dx/|X|$. Thus $A_{\Dop}=|X|B$ and $\gamma_j\asymp j^{2/d}$. Under
Neumann conditions the nullspace consists of the constants. For $\Dop=B$ we get $A_{\Dop}=|X|B^2$ and
$\gamma_j\asymp j^{4/d}$. The same order holds for the Helmholtz operator
$\Dop=B-\kappa^2I$, whose nullspace is nontrivial if and only if $\kappa^2$
is an eigenvalue of $B$. On the torus $\mathbb T^d$ we can take $B=-\Delta$
with periodical boundary conditions. Then $(e_j)$ is the Fourier basis, $L$
is the integral operator of a translation-invariant Sobolev kernel, and the
nullspace of $\Dop=\nabla$ again consists of the constants. The case
$d=\eta=\alpha=1$ is considered in Example \ref{ex:derivative} below.
\end{example}

\begin{example}[Regular Sturm--Liouville laws]
\label{ex:sturm-liouville}
Let $X=[0,1]$ with uniform design and let
\[
 Bu=-(p(x)u'(x))'+q(x)u(x)
\]
be a Sturm--Liouville operator on $L^2(X,dx)$, where $p$ and $q$ are
smooth real functions with $\inf_xp(x)>0$, and the boundary conditions are
separated and self-adjoint. By \citet{fulton1994sturm}, the eigenfunctions
$(\phi_j)$ of $B$ form an orthonormal basis of $L^2(X,dx)$, and
\begin{equation} \label{eq:sturm-liouville-spectrum}
 B\phi_j=\nu_j\phi_j,
 \qquad \nu_j\asymp j^2.
\end{equation}
If the physical law is given by
$\Dop=B-\zeta I$, then
\[
 A_{\Dop}=(B-\zeta I)^2,
 \qquad
 \gamma_j=(\nu_j-\zeta)^2\asymp j^4.
\]
For $\eta>1/2$ we take the kernel with integral operator
\[
 L=c(I+B^2)^{-\eta/2}.
\]
Since the coefficents are regular, the normalized eigenfunctions are
uniformly bounded, and for $\eta>1/2$ the series
$\sum_j(1+\nu_j^2)^{-\eta/2}\phi_j(x)\phi_j(x')$ converges uniformly. Thus,
$L$ is the integral operator of a bounded kernel, and $c$ is chosen such
that $K(x,x)\le1$. The
eigenvalues of $L$ and the corresponding exponents are
\[
 \mu_j=c(1+\nu_j^2)^{-\eta/2}\asymp j^{-2\eta},
 \qquad
 s=\frac{1}{2\eta},
 \qquad
 a=\frac{1}{\eta}.
\]
Thus, Assumptions \ref{ass:commuting} and \ref{ass:polyspec} are satisfied
with $a>s/2$. The nullspace of the exact law depends on $\zeta$. If $\zeta$
is not an eigenvalue of $B$ we have $\ker\Dop=\{0\}$. If $\zeta=\nu_m$, the
exact law determines $u$ up to a multiple of $\phi_m$, so only one
coefficient remains to be estimated, and this is possible with the parametric
rate. Also a first order law like $\Dop u=u'+b(x)u$ gives, under
suitable boundary conditions, a regular Sturm--Liouville operator
$\Dop^*\Dop$ with $\gamma_j\asymp j^2$ and $a=1/(2\eta)$. This covers
variable coefficient and non periodic versions of Example
\ref{ex:derivative}.
\end{example}

The next corollary gives the convergence rate of PI-KRR for polynomial
spectra, its proof is in Appendix \ref{app:polynomial-upper}.

\begin{corollary}[Polynomial convergence rate]\label{cor:plain-polynomial}
Let the model and noise assumptions of Theorem \ref{thm:pikr} hold together
with Assumptions \ref{ass:commuting} and \ref{ass:polyspec}, and assume that
$k_0<\infty$ and $a>s/2$.
Suppose that $R^2\ge\sigma^2/n$ and $\delta^2\ge\sigma^2/n$, and set
\[
 A_R=R^{2s/(2r+s)}(\sigma^2/n)^{2r/(2r+s)},\qquad
 A_D=\delta^{2s/(2a+s)}(\sigma^2/n)^{2a/(2a+s)}.
\]
If the two parameters are chosen as
\begin{equation} \label{eq:plain-tuning}
 (\lambda,\mu)=
 \begin{cases}
 ((\sigma^2/(nR^2))^{1/(2r+s)},\,0),& A_R\le A_D,\\[2pt]
 \left(\min\{1,((A_D+\sigma^2/n)/R^2)^{1/(2r)}\},
       (\sigma^2/(n\delta^2))^{2a/(2a+s)}\right),& A_D<A_R ,
 \end{cases}
\end{equation}
and \eqref{eq:plain-stability} holds for these parameters, then
\begin{equation} \label{eq:plain-polynomial-rate}
 \sup_{u\in\mathcal F_r(R,\delta)}
 \mathbb E_u\|\widehat u_{\lambda,\mu}-u\|_{\rho_X}^2
 \lesssim k_0\frac{\sigma^2}{n}+\min\{A_R,A_D\},
\end{equation}
where the implicit constant may depend on $r,s,a$ and on the fixed spectral
model, but not on $n$ and $\delta$.
\end{corollary}

Let us comment on the rates in \eqref{eq:plain-polynomial-rate}. The term
$A_R$ is the classical rate of KRR under a source condition and polinomial
decay of the eigenvalues \citep{caponnetto2007optimal}, and it is obtained
with $\mu=0$. New is the term $A_D$ which comes from the physical penalty. For
fixed $\delta>0$ its exponent is $2a/(2a+s)$ and not $2r/(2r+s)$, so the law
improves the exponent only for $a>r$, when it imposes more regularity then
the source condition. For $a\le r$ the penalty can still give a smaller
risk for given $n$ if $\delta$ is small enough, we discuss this in Section
\ref{sec:polynomial-optimality}. The term $k_0\sigma^2/n$ is the parametric
rate of estimating the $k_0$ coefficients in $\ker\Dop$, which are not determined by
the law. It vanishes if $k_0=0$ (then $\Dop u=0$ only for $u=0$), and by Theorem \ref{thm:nullspace} it can not be avoided for
$k_0>0$ under the condition \eqref{eq:nonbinding}.

For fixed $R,\sigma>0$ the tuning \eqref{eq:plain-tuning} satisfies
\eqref{eq:plain-stability} for large $n$ if $r>1/2$, and also for $r=1/2$ if
the common eigenfunctions are uniformly bounded. These statements and
Corollary \ref{cor:plain-polynomial} are proven in Appendix
\ref{app:polynomial-upper}.

\section{Lower Bounds and Minimax Optimality}
\label{sec:minimax}

For the minimax lower bounds we assume the noise in the regression model \eqref{eq:model} to have 
a Gaussian distribution \footnote{The Gaussian assumption can be relaxed
\citep[Assumption (B)(ii), Eq.~(2.29)]{tsybakov2009introduction}.
We use Gaussian errors to keep the lower-bound proof simple.} with mean zero and variance $\sigma^2$. We define the minimax risk by
\begin{equation} \label{eq:minimax}
 \Rreg(R,\delta)
 =\inf_{\widehat u}\sup_{u\in\mathcal F_r(R,\delta)}
       \mathbb E_u \|\widehat u-u\|_{\rho_X}^2,
\end{equation}
where infimum is over all measurable estimators of $(x_i,\widetilde y_i)_{i=1}^n$.

\subsection{A General Spectral Lower Bound}
\label{sec:spectral-lower}

We begin with a general lower bound using the standard reduction to multiple testing
described in \citet[Section~2.2]{tsybakov2009introduction}. We take the hypotheses to 
be linear combinations of the first $m$
eigenfunctions of $Q_{R,\delta}$, ordered by nondecreasing eigenvalue
as in \eqref{eq:ellipsoid-spectral}. We write
$0<q_1(R,\delta)\le q_2(R,\delta)\le\cdots$ for its eigenvalues,
counted with multiplicity.

\begin{theorem}[Spectral minimax lower bound]
\label{thm:general}
Let Assumptions \ref{ass:design}--\ref{ass:compat} hold, and for $r>0$,
$n\ge1$, $R>0$ and $\delta\in(0,\infty]$ set
\begin{equation} \label{eq:benchmark}
    \mathfrak{r}_n(R,\delta)
    \coloneqq
    \inf_{m\ge0}\left\{\frac{m\sigma^2}{n}
      + \frac{1}{q_{m+1}(R,\delta)}\right\},
\end{equation}
Then, for a numerical constant $c>0$,
\begin{equation} \label{eq:thm1}
 \Rreg(R,\delta)\ge
 \frac c3\,\mathfrak r_n(R,\delta).
\end{equation}
\end{theorem}

The proof is
given in Appendix \ref{app:proof-lower-general}. Let us comment on the bound \eqref{eq:thm1}. Let $\Pi_m$ be
the orthogonal projection onto the first $m$ eigenfunctions of
$Q_{R,\delta}$. Then
$\sup_{u\in\mathcal E_{R,\delta}}\|u-\Pi_mu\|_{\rho_X}^2=q_{m+1}^{-1}$,
while estimating the $m$ coeficients of $\Pi_mu$ costs a variance of
order $m\sigma^2/n$. So $\mathfrak r_n(R,\delta)$ is the best bias--variance
trade-off for such projections, and by Theorem \ref{thm:general} no
estimator can be better by more then a constant factor. 

\subsection{Minimax Bounds under Exact Physics}
\label{sec:nullspace}

Theorem \ref{thm:general} does not cover the case $\delta=0$, since the
form \eqref{eq:form} is defined only for $\delta>0$. When physics is satisfied exactly, i.e., $u\in\ker\Dop$, the law does not uniquely determine $u$. For
example, for the periodic derivative $\Dop=d/dx$ the equation $u'=0$ only
gives $u\equiv c$ with an unknown constant $c$, and with Gaussian noise we
have to estimate the mean $c$ from observations 
$y_i=c+\varepsilon_i$.

Let $b_1\le b_2\le\cdots$ be the eigenvalues of the source form
$u\mapsto\|L^{-r}u\|_{\rho_X}^2$ restricted to $\mathcal Q\cap\ker\Dop$,
where we set $b_j=\infty$ for $j>k_0$. Then $\mathcal F_r(R,0)$ is an
ellipsoid in $\ker\Dop$ with squared semi-axes $R^2/b_j$, and similarly to
\eqref{eq:benchmark} we define
\begin{equation} \label{eq:nullspace-benchmark}
 \mathfrak r_n^0(R)
 \coloneqq
 \inf_{m\ge0}\left\{\frac{m\sigma^2}{n}+\frac{R^2}{b_{m+1}}\right\}.
\end{equation}

\begin{theorem} \label{thm:nullspace}
Let Assumptions \ref{ass:design}--\ref{ass:compat} hold.
Then, for every $\delta\in[0,\infty]$,
\begin{equation} \label{eq:exact}
 \Rreg(R,\delta)\ge \Rreg(R,0)\gtrsim
 \mathfrak r_n^0(R).
\end{equation}
If $0<k_0<\infty$ and
\begin{equation} \label{eq:nonbinding}
 R^2/b_{k_0}\ge k_0\sigma^2/n,
\end{equation}
then $\mathfrak r_n^0(R)=k_0\sigma^2/n$.
If $k_0=\infty$, $b_j\asymp j^{2r/s_0}$ for some $s_0>0$, and
$b_1\asymp1$, then
\[
 \mathfrak r_n^0(R)\asymp
 R^2\wedge
 R^{2s_0/(2r+s_0)}(\sigma^2/n)^{2r/(2r+s_0)} .
\]
The constant in \eqref{eq:exact} is numerical, and in the last relation the
constants can also depend on $r,s_0$ and on the spectral comparison
constants.
\end{theorem}

Theorem \ref{thm:nullspace} shows that an exact equation does not allways
reduce the problem to a finite-dimensional one. If $0<k_0<\infty$,
condition \eqref{eq:nonbinding} leads to the parametric lower bound
$k_0\sigma^2/n$. On the other side, the rate can be slower if the nullspace
is infinite-dimensional. For $k_0=0$ we have $u=0$, and both $\Rreg(R,0)$
and $\mathfrak r_n^0(R)$ are equal zero. The proof of Theorem
\ref{thm:nullspace} is given in Appendix \ref{app:proof-nullspace-main}.

\begin{remark}\label{rem:nonbinding}
Since $b_1\le b_2\le\cdots$, condition \eqref{eq:nonbinding} means that
the squared semi-axes $R^2/b_j$, $j=1,\dots,k_0$, of the ellipsoid
$\mathcal F_r(R,0)$ are all at least $k_0\sigma^2/n$. For fixed $R>0$ and
finite $k_0$ it is fulfilled for large $n$.
\end{remark}

For $0<k_0<\infty$ the lower bound of Theorem \ref{thm:nullspace} is
attained by least squares on a basis of $\ker\Dop$, where the estimator is
set to zero if the empirical Gram matrix is bad conditioned.

\begin{corollary}[Minimax rate under an exact law]
\label{cor:exact-finite}
Let the assumptions of Theorem \ref{thm:nullspace} hold, and let $r\ge1/2$
and $0<k_0<\infty$. Then, for fixed $R,\sigma>0$ and fixed kernel, physical
operator and design distribution,
\begin{equation}\label{eq:exact-finite-rate}
 \Rreg(R,0)\asymp k_0\frac{\sigma^2}{n}
\end{equation}
for all $n$ large enough. The upper bound is attained by the stabilized
least-squares estimator in $\ker\Dop$ defined in Appendix
\ref{app:exact-finite-proof}. The constants in \eqref{eq:exact-finite-rate}
are numerical, and the required sample size can depend from $R,\sigma,r$ and
on the model.
\end{corollary}

In the periodic derivative example also PI-KRR with finite penalty weights
attains this rate (Corollary \ref{cor:regression}). Note, that $k_0$
depends on the boundary conditions in $\dom(\Dop)$. For example, for
$\Dop=\nabla$ we have $k_0=1$ under Neumann conditions and $k_0=0$ under
Dirichlet conditions.

\subsection{Minimax Rates under Polynomial Spectra}
\label{sec:polynomial-optimality}

For polynomial spectra Theorem \ref{thm:general} and the nullspace bound
give together an explicit lower bound on the minimax risk.

\begin{corollary}[Polynomial minimax lower bound]\label{cor:polynomial}
Let Assumptions \ref{ass:design}--\ref{ass:compat}, \ref{ass:commuting} and
\ref{ass:polyspec} hold. Then, for $R>0$ and $\delta\in(0,\infty]$,
\begin{equation} \label{eq:polyrate}
    \Rreg(R,\delta)
    \gtrsim \mathfrak r_n^0(R)+
    \min\left\{
      R^2 \wedge
      R^{\frac{2s}{2r+s}}(\sigma^2/n)^{\frac{2r}{2r+s}},
      \quad
      \delta^2 \wedge
      \delta^{\frac{2s}{2a+s}}(\sigma^2/n)^{\frac{2a}{2a+s}}
    \right\}.
\end{equation}
In particular, if $R^2\ge\sigma^2/n$ and
$\delta^2\ge\sigma^2/n$, then
\begin{equation} \label{eq:polyrate-clean}
    \Rreg(R,\delta)
    \gtrsim \mathfrak r_n^0(R)+
    \min\left\{
      R^{\frac{2s}{2r+s}}(\sigma^2/n)^{\frac{2r}{2r+s}},
      \quad
      \delta^{\frac{2s}{2a+s}}(\sigma^2/n)^{\frac{2a}{2a+s}}
    \right\}.
\end{equation}
The constants in \eqref{eq:polyrate} and \eqref{eq:polyrate-clean} depend
only on $r,s,a$ and on the spectral comparison constants.
\end{corollary}

The proof is given in Appendix \ref{app:polynomial-benchmark}. Combinig
this lower bound with Corollary \ref{cor:plain-polynomial} we get the
following minimax result.

\begin{corollary}[Minimax optimality of PI-KRR]
\label{cor:polynomial-optimality}
Under the hypotheses of Corollary \ref{cor:plain-polynomial}, assume, when
$k_0>0$, the nonbinding condition \eqref{eq:nonbinding}. Write
\[
 A_R=R^{2s/(2r+s)}(\sigma^2/n)^{2r/(2r+s)},\qquad
 A_D=\delta^{2s/(2a+s)}(\sigma^2/n)^{2a/(2a+s)}.
\]
Then
\begin{equation}\label{eq:minimax-polynomial}
 \Rreg(R,\delta)\asymp
 k_0\frac{\sigma^2}{n}+\min\{A_R,A_D\},
\end{equation}
and PI-KRR with the tuning \eqref{eq:plain-tuning} attains this rate.
The comparison constants depend on the same quantities as in Corollary
\ref{cor:plain-polynomial}, and they do not depend on $n$ and $\delta$.
\end{corollary}

Thus the minimax rate \eqref{eq:minimax-polynomial} is the parametric term
$k_0\sigma^2/n$ of the nullspace plus $\min\{A_R,A_D\}$ for it's orthogonal
complement. This requires $R^2,\delta^2\ge\sigma^2/n$ and the stability
condition of Corollary \ref{cor:plain-polynomial}; for smaller radii
\eqref{eq:polyrate} still hold, but we have no matching upper bound in
general. The proof is completed in Appendix
\ref{app:proof-polynomial-optimality}.

\paragraph{Required physical accuracy.}
Comparing $A_D$ with the rate $A_R$ of ordinary KRR, we get
$A_D/A_R=(\delta/\dcrit)^{2s/(2a+s)}$ with
\begin{equation}\label{eq:dcrit}
 \dcrit=
 R^{\frac{2a+s}{2r+s}}
 \left(\frac{\sigma^2}{n}\right)^{\frac{r-a}{2r+s}},
\end{equation}
so the physical constraint gives the smaller term exactly when
$\delta<\dcrit$. Let $R$ and $\sigma$ be fixed. For the component orthogonal
to $\ker\Dop$ we can distinguish between the following three regimes.
\begin{itemize}
  \item {\em Regime A: $a<r$.} The law imposes weaker regularity then the
  source condition. In this case $\dcrit\to0$ as $n\to\infty$, and for any
  fixed $\delta>0$ the rate coincides for large $n$ with the rate of
  ordinary KRR, which has the exponent $2r/(2r+s)$. Thus, the law can
  improve the bound for a given sample size but it cannot improve the
  asymptotic exponent. We have $A_D\lesssim A_R$ for growing $n$ only if
  the physical error decreases as $\delta_n\lesssim n^{-(r-a)/(2r+s)}$.

  \item {\em Regime B: $a=r$.} In this case the threshold is $\dcrit=R$,
  and by \eqref{eq:minimax-polynomial} the effective radius is
  $R\wedge\delta$. For fixed $\delta>0$, a tighter physical constraint
  improves the dependance on the radius, but the convergence exponent stays
  the same. If $R^2,\delta^2\ge\sigma^2/n$, the ratio of the rates for this
  component without and with physical information is of order
  $(R/(R\wedge\delta))^{2s/(2r+s)}$.

  \item {\em Regime C: $a>r$.} The law imposes more regularity than the source
  condition, $\dcrit$ grows with $n$, and every fixed $\delta>0$ is
  eventualy below it; the exponent improves from $2r/(2r+s)$ to
  $2a/(2a+s)$ without any decrease of $\delta$.
\end{itemize}

Let us return to the elliptic operators of
Example~\ref{ex:elliptic-polyspec}. In this case
$s=d/(2\eta)$ and $a=\alpha/(2\eta)$, so that the three
regimes above correspond to comparing the order $\alpha$
of the differential operator with the smoothness $2\eta r$
of the target:
\[
 a<r\iff\alpha<2\eta r,\qquad a=r\iff\alpha=2\eta r,\qquad
 a>r\iff\alpha>2\eta r .
\]
In particular, for fixed $\delta>0$ the convergence exponent improves if
and only if $\alpha>2\eta r$.

For elliptic operators with constant coefficients of order $\alpha>d/2$
and Sobolev smoothness $2\eta r>\alpha$, i.e., in Regime~A, the same two
terms $A_R$, $A_D$ and the same threshold \eqref{eq:dcrit} appear in
\citet[Theorem~4.1 and Proposition~4.2]{doumeche2026minimax}; the
contribution of the exact solutions is different there, see Section
\ref{sec:pikm}.

\paragraph{A Periodic Example: Approximate and Exact Physics.}
\label{sec:regression-corollary}

Finally we look at a periodic version of the first-derivative example of
\citet[Section 5]{doumeche2024kernel}. Here the upper and lower rates match
uniformly in $\delta\in[0,\infty]$, so also for small physical errors and for
the exact law.

\begin{example} \label{ex:derivative}
Let $X=\mathbb T=[0,1)$ be the circle with uniform design, and consider the
normalized periodic Sobolev kernel
\[
 K(x,x')=c_K\sum_{k\in\mathbb Z}
            \frac{e^{2\pi i k(x-x')}}{1+(2\pi k)^2},
 \qquad
 c_K=\left(\sum_{k\in\mathbb Z}(1+(2\pi k)^2)^{-1}\right)^{-1}.
\]
Then $K(x,x)=1$, the RKHS is $H^1(\mathbb T)$, and
$\|u\|_{\mathcal H}^2=c_K^{-1}(\|u\|_2^2+\|u'\|_2^2)$.
Let $\Dop=d/dx$ on $H^1(\mathbb T)$ and $r=1/2$. The real Fourier basis
diagonalizes both $L$ and $\Dop^*\Dop$, and it is bounded by $\sqrt2$.
Hence $s=a=1/2$, and the nullspace consists of the constant fuctions. We
write $v=\sigma^2/n$. The next corollary gives the minimax risk and
the tuning parameters for the emprical PI-KRR estimator.
\end{example}

\begin{corollary} \label{cor:regression}
In Example \ref{ex:derivative}, let noise be Gaussian with variance $\sigma^2>0$ and let $R$ belong to a fixed compact subset
of $(0,\infty)$. Then, for all sufficiently large $n$,
\begin{equation} \label{eq:periodic-risk}
 \Rreg(R,\delta)\asymp
 \frac{\sigma^2}{n}
+\min\left\{w^2,\,
w^{2/3}\left(\frac{\sigma^2}{n}\right)^{2/3}\right\},
\qquad w=\min\{\sqrt{c_K}R,\delta\},
\end{equation}
uniformly in $\delta\in[0,\infty]$.
The upper bound is attained by \eqref{eq:pikr-centered} with
\begin{equation} \label{eq:periodic-tuning}
 \lambda=c_K\sigma^2/(nR^2),\qquad
 h_*=\min\{1,(\sigma^2/(nw^2))^{2/3}\},\qquad
 \mu=h_*-\lambda/c_K ,
\end{equation}
where $h_*=1$ at $w=0$.
\end{corollary}

The proof of Corollary \ref{cor:regression} is given in Appendix
\ref{app:periodic-proof}.

In particular, at $\delta=0$ the same estimator with finite penalty weights
has risk of order $\sigma^2/n$, and for fixed $R$ the gain over the case
without physical information is of order $R^{2/3}v^{-1/3}$. On the other
hand, once $\delta\lesssim\sigma/\sqrt n$, a more accurate law can improve
this risk only by a constant factor.

\section{Simulation}
\label{sec:simulation}

In this section we illustrate a simple example how the accuracy of the
physical equation affects the prediction. We consider the one-dimensional
regression model $Y_i=f_\delta(X_i)+\varepsilon_i$, $i=1,\ldots,n$, with
independent $X_i\sim\operatorname{Unif}[0,1]$ and
$\varepsilon_i\sim N(0,1)$. Let $Bf=-((1+x)f')'$ with $f(0)=f(1)=0$, and
let $(\nu_j,\phi_j)$ be its eigenpairs, with increasing eigenvalues and
$L^2[0,1]$-orthonormal eigenfuctions. As physical law we take
$Bf=\nu_1f$ with the normalized residual operator
\begin{equation}\label{eq:simulation-law}
 \Dop=\frac{B-\nu_1 I}{\nu_2-\nu_1},
\end{equation}
and as regression function
$f_\delta(x)=0.4\phi_1(x)+\delta\phi_2(x)$ with $0\le\delta\le0.2$. Since
$\Dop\phi_1=0$ and $\Dop\phi_2=\phi_2$ we have $\|\Dop f_\delta\|_2=\delta$.
We compare the ordinary KRR, PI-KRR and the fit $\widehat c\phi_1$ under the
exact law, where $\widehat c=\sum_i\phi_1(X_i)Y_i/\sum_i\phi_1(X_i)^2$.
Both kernel methods use the kernel with integral operator $L=c_KB^{-1}$,
truncated to the first 64 eigenfunctions, and $c_K=4/\log 2$ gives
$K(x,x)\le1$. Here $s=1/2$, $a=1$, and $f_\delta$ satisfies the source
condition with $r=1/2$ and $R=1$ for every $\delta\in[0,0.2]$, therefor we
are in the Regime C of Section \ref{sec:polynomial-optimality}. For KRR we
choose $\lambda=n^{-2/3}$, and for PI-KRR the tuning \eqref{eq:plain-tuning}
if $\delta^2\ge1/n$, otherwise $\lambda=1/n$ and $\mu=1$. So both kernel
methods know $R$ and the noise level, and PI-KRR knows in addition $\delta$.

The accuracy of an estimator $\widehat f$ is measured by the mean
integrated squared error
$$
 \operatorname{MISE}(\widehat f;f_\delta)
 =\mathbb E\int_0^1\bigl(\widehat f(x)-f_\delta(x)\bigr)^2\,dx .
$$
All three estimators are linear in $Y_1,\dots,Y_n$, so for given inputs the
expectation over the noise can be computed explicitly, and we average it
over 40 independent input samples, the same for all methods. Monte Carlo
standard errors are below $1\%$ of estimates. The eigenpairs we compute by
finite differences on uniform grid with 2047 interior points, and the values
$\phi_j(X_i)$ by cubic spline interpolation. Since $f_\delta$ and all
estimators lie in the span of $\phi_1,\dots,\phi_{64}$, the integrated
squared error is computed from the coefficients. As a check, for $n=8192$
and $\delta=0.2$ we repeated the computation with 128 modes and 4095
interior points on eight designs, the estimated MISEs changed less then
$0.3\%$.

\begin{figure}[!htb]
 \centering
 \includegraphics[width=\textwidth]{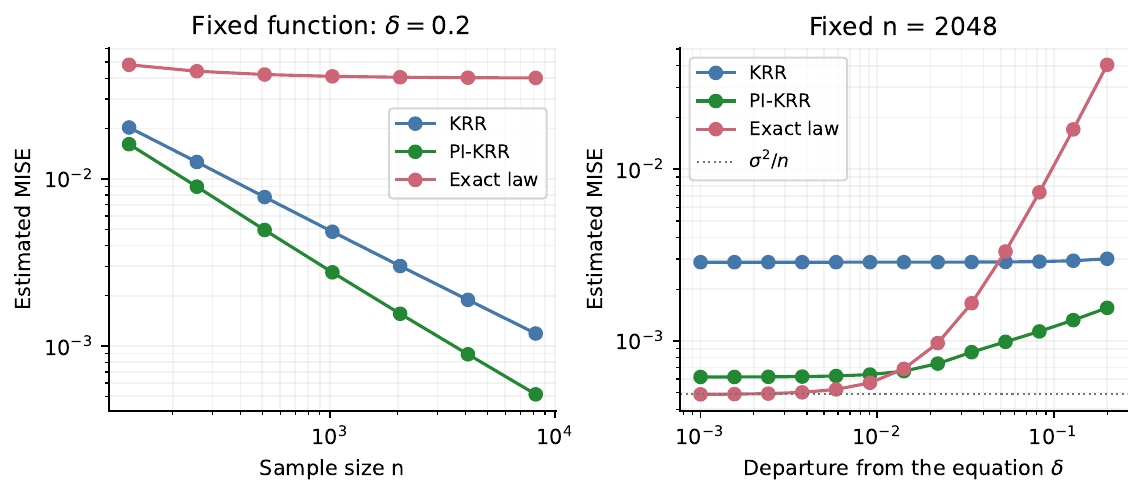}
 \caption{Estimated MISE of KRR, PI-KRR and of the fit under the exact
 law. Left: $\delta=0.2$ and varying $n$. Right: $n=2048$ and varying
 $\delta$. Dotted line: $1/n$.}
 \label{fig:sturm-liouville-simulation}
\end{figure}

\paragraph{Varying the sample size.}
First we take $\delta=0.2$ and $n=2^7,\ldots,2^{13}$ (left panel of Figure
\ref{fig:sturm-liouville-simulation}). For all these sample sizes PI-KRR has
smaller error then ordinary KRR, at $n=8192$ for example the MISE of PI-KRR
is $5.14\times10^{-4}$ and of KRR $1.19\times10^{-3}$, so less then a half.
The error of the fit under exact law stays near $0.04$. The reason is that
the component $0.2\phi_2$ of $f_{0.2}$, with squared norm $0.04$, can not
be approximated by multiples of $\phi_1$.

\paragraph{Varying the accuracy of the equation.}
Next we fix $n=2048$ and take 13 values of $\delta$ between $10^{-3}$ and
$0.2$ on a logarithmic scale (right panel). The error of PI-KRR is getting
smaller when the equation is more accurate. For small $\delta$ PI-KRR and the
exact-law fit both have errors of order $1/n$, since then the second
component is small and remains mainly the error of estimating the
coefficient of $\phi_1$. At $\delta=0$ we got MISE $6.17\times10^{-4}$ for
PI-KRR and $4.88\times10^{-4}$ for the exact-law fit, while
$1/n=4.88\times10^{-4}$. Thus, to impose the equation exactly is good if the
physical error is small, while for bigger errors PI-KRR is better, since it
allows to deviate from the equation.

\FloatBarrier

\section{Conclusion and Future Directions}

We studied physics-informed kernel ridge regression when the physical
equation holds only approximately. We gave upper bounds for the estimator and
minimax lower bounds on the class defined by the source condition and the
physical constraint, and under the conditions of Corollary
\ref{cor:polynomial-optimality} these bounds match. 
Our analysis show when the physical constraint improves the convergence rate, 
and when it does not. In particular, when  the kernel and the physical operator have a common eigenbasis,
the convergence rate improves if the law imposes more regularity then the source condition, i.e. 
the target is smoother than the source condition suggests. For an exact
law with finite-dimensional nullspace, the parametric rate $k_0\sigma^2/n$ is minimax optimal.

Several questions remain open. The first question concerns removing the
assumption of a common eigenbasis for the kernel and the physical operator.
For PDEs with constant 
coefficients and without boundary values, such results were obtained by
\citet{doumeche2026minimax}, where the nullspace is infinite-dimensional, and
for general operators with infinite-dimensional nullspace we do not know if
uniform rates as $\delta\to0$ are possible. Second question concerns adaptation to the unknown parameters. 
Our penalty weights depend on the parameters 
of the class and from the noise level, and a data-driven choice with 
minimax guarantees are not considered in our setting.
\citet{doumeche2026minimax} analyzed a validation procedure under
sub-Gaussian noise, and for Gaussian process models the parameters can be
chosen by the Physics-Informed Log Evidence criterion of
\citet{daniels2026uncertainty}. 

\acks{This work was supported by the LMBayes project (Linguistic Meaning and
Bayesian Modelling), funded through the Leibniz Competition.}

\section*{AI Disclosure}

The author used OpenAI Codex to help draft and edit the manuscript and review parts of the proofs. The author takes responsibility for the final manuscript.

\appendix

\section{Proofs of the Prediction Bounds and Convergence Rates}
\label{app:upper}

In this appendix we prove the results from Section \ref{sec:generalization}
and Corollary \ref{cor:regression}.

\subsection{Approximation and Covariance Estimates}

\begin{lemma}[Approximation error]
\label{lem:biasvar}
For every $u\in\mathcal F_r(R,\delta)$ we have
\begin{equation} \label{eq:plain-bias-general}
 \|u_{\lambda,\mu}-u\|_{\rho_X}^2
 \le\lambda R^2+\mu\delta^2 .
\end{equation}
Here and below $\mu\delta^2$ is set to zero when $\mu=0$, including the case
$\delta=\infty$, and the same convetion is used for $\beta\delta^2$ when
$\beta=0$. If Assumption \ref{ass:commuting} holds, then
\begin{align}
 N_{\lambda,\mu}
 &=\sum_j\frac{1}{1+\lambda/\mu_j+\mu\gamma_j},
 \label{eq:plain-dimension}\\
 \|u_{\lambda,\mu}-u\|_{\rho_X}^2
 &=\sum_j\left(\frac{\lambda/\mu_j+\mu\gamma_j}
                         {1+\lambda/\mu_j+\mu\gamma_j}\right)^2
                    |\langle u,e_j\rangle_{\rho_X}|^2
 \le 2R^2\lambda^{2r}+\frac{\mu\delta^2}{2}.
 \label{eq:plain-bias-commuting}
\end{align}
For $\mu=0$ we have the sharper bound
$\|u_{\lambda,0}-u\|_{\rho_X}^2\le R^2\lambda^{2r}$, which holds without
Assumption \ref{ass:commuting}.
\end{lemma}

\begin{proof}
Since $u\in\mathcal H_\beta$ and $u_{\lambda,\mu}$ minimizes
\eqref{eq:pikr-population}, we have
\[
 \|u_{\lambda,\mu}-u\|_{\rho_X}^2
 \le\lambda\|u\|_{\mathcal H_\beta}^2
 =\lambda\|u\|_{\mathcal H}^2+\mu\|\Dop u\|_{\mathbb G}^2
 \le\lambda R^2+\mu\delta^2 ,
\]
where $\|u\|_{\mathcal H}=\|L^{r-1/2}g\|_{\rho_X}\le R$ since $r\ge1/2$ and
$\|L\|\le1$. This is \eqref{eq:plain-bias-general}.

Let now Assumption \ref{ass:commuting} hold, and write
$u_j=\langle u,e_j\rangle_{\rho_X}$. Notice that
$t_j=(\mu_j^{-1}+\beta\gamma_j)^{-1}$ are the eigenvalues of $L_\beta$, and
$\lambda/t_j=\lambda/\mu_j+\mu\gamma_j$. This gives \eqref{eq:plain-dimension} and the identity in \eqref{eq:plain-bias-commuting}. 
For the inequality in \eqref{eq:plain-bias-commuting}, put $a_j=\lambda/\mu_j$ and $b_j=\mu\gamma_j$.
The map
$x\mapsto x/(1+x)$ is subadditive and $x^2/(1+x)^2\le x/4$ for $x\ge0$, hence
\[
 \left(\frac{a_j+b_j}{1+a_j+b_j}\right)^2
 \le 2\left(\frac{a_j}{1+a_j}\right)^2+\frac{b_j}2
 =\frac{2\lambda^2}{(\mu_j+\lambda)^2}+\frac{\mu\gamma_j}2 .
\]
With $u_j=\mu_j^rg_j$ and $\sup_{t>0}\lambda^2t^{2r}/(t+\lambda)^2\le\lambda^{2r}$
for $r\le1$ we obtain
\[
 \|u_{\lambda,\mu}-u\|_{\rho_X}^2
 \le 2\lambda^{2r}\sum_jg_j^2+\frac\mu2\sum_j\gamma_ju_j^2
 \le 2R^2\lambda^{2r}+\frac\mu2\|\Dop u\|_{\mathbb G}^2 ,
\]
which gives \eqref{eq:plain-bias-commuting}.
\end{proof}

\paragraph{An explicit sample-size condition.}
\label{app:sample-size}
In the proof of Theorem \ref{thm:pikr} we use the logarithmic factor
\begin{equation} \label{eq:plain-log-factor}
 \tau_\lambda=\log\left(e+\frac{32(1+\lambda)}{\lambda^2}\right).
\end{equation}
We will prove the prediction bound under the explicit condition
\begin{equation} \label{eq:plain-stability-explicit}
 n\ge\max\left\{2,\,
 512\,\tau_\lambda\ell_{\lambda,\mu}\right\}.
\end{equation}
This condition is of the form \eqref{eq:plain-stability}. Indeed, for
every $\lambda>0$,
\[
 \log(e+\lambda^{-1})\le\tau_\lambda
 \le\log32+2\log(e+\lambda^{-1})
 \le6\log(e+\lambda^{-1}),
\]
where the upper estimate follows from
$e+32(\lambda^{-1}+\lambda^{-2})\le32(e+\lambda^{-1})^2$
and $\log(e+\lambda^{-1})\ge1$.
Hence $C_0=3072$ is enough in \eqref{eq:plain-stability}. The (somewhat
unusual) form of $\tau_\lambda$ is chosen so that samples with a poorly
conditioned covariance give only a small contribution to the expected risk,
see \eqref{eq:pikr-bad-event}.

We will use the following concentration inequality for sums of independent
self-adjoint operators. It is the intrinsic-dimension matrix Bernstein
inequality \citep[Theorem 7.3.1]{tropp2015introduction}, extended to
separable Hilbert spaces by the projection argument of
\citet[Section 3.2]{minsker2017some}.

\begin{theorem}[Bernstein inequality for self-adjoint operators]
\label{thm:operator-bernstein}
Let $S_1,\ldots,S_k$ be independent self-adjoint random bounded operators
on a separable Hilbert space $\mathcal E$, strongly measurable in operator
norm, such that $\mathbb E S_j=0$ and $\|S_j\|_{\rm op}\le b$ almost surely
for some $b>0$. Let $V$ be a nonzero positive trace-class operator with
$\sum_j\mathbb E S_j^2\preceq V$, and put $Z=\sum_jS_j$ and
$v=\|V\|_{\rm op}$. Then, for every $q\ge\sqrt v+b/3$,
\begin{equation}\label{eq:operator-bernstein}
 \mathbb P(\|Z\|_{\rm op}>q)
 \le8\,\frac{\operatorname{Tr}(V)}{v}\exp\left\{-\frac{q^2}{2(v+bq/3)}\right\}.
\end{equation}
\end{theorem}

\begin{proof}
Let $e_1$ be a unit eigenvector of $V$ with
eigenvalue $v$, and let $Q_m$ be the orthogonal projections onto
increasing finite-dimensional subspaces that contain $e_1$ and whose union
is dense in $\mathcal E$. Since $(Q_mSQ_m)^2\preceq Q_mS^2Q_m$ for
self-adjoint $S$, the matrices $Q_mS_jQ_m$ fulfill the assumptions of
\citet[Theorem 7.3.1]{tropp2015introduction} with variance bound
$V_m=Q_mVQ_m$, where $\|V_m\|_{\rm op}=v$ and
$\operatorname{Tr}(V_m)\le\operatorname{Tr}(V)$. So
\eqref{eq:operator-bernstein} is true for $Q_mZQ_m$ with constants
independant of $m$, and since $\|Q_mZQ_m\|_{\rm op}\uparrow\|Z\|_{\rm op}$,
letting $m\to\infty$ we get the claim, cf.
\citet[Section 3.2]{minsker2017some}.
\end{proof}

\begin{lemma}[Covariance stability] \label{lem:plain-stability}
Put $N=N_{\lambda,\mu}$, $\ell=\ell_{\lambda,\mu}$ and
\[
 A=(T_\beta+\lambda I)^{-1/2}
       (T_\beta-T_{\mathbf x,\beta})(T_\beta+\lambda I)^{-1/2}.
\]
Let $t\ge1$ and assume that
\begin{equation} \label{eq:plain-tail-stability}
 n\ge\max\{2,\,128\ell[t+\log(4(N+1))]\}.
\end{equation}
Then the design event $G=\{\|A\|_{\rm op}\le1/2\}$ satisfies
\begin{equation} \label{eq:plain-conditional-stability}
 \mathbb P(G^c\mid x_i=x)\le2e^{-t}
 \quad\text{for $\rho_X$-almost every $x$ and every $i=1,\ldots,n$}.
\end{equation}
Consequently, $\mathbb P(G^c)\le2e^{-t}$ and, for every nonnegative
integrable function $h$,
\begin{equation} \label{eq:plain-weighted-event}
 \mathbb E\!\left[\mathbf1_{G^c}\frac1n\sum_{i=1}^n h(x_i)\right]
 \le2e^{-t}\int h\,d\rho_X .
\end{equation}
Moreover, $\|(I-A)^{-1}\|_{\rm op}\le2$ on $G$.
\end{lemma}

\begin{proof}
Let
$$
 \xi(x)=(T_\beta+\lambda I)^{-1/2}(K_{\beta,x}\otimes K_{\beta,x})
        (T_\beta+\lambda I)^{-1/2},\qquad
 M=\mathbb E\xi(x)=T_\beta(T_\beta+\lambda I)^{-1}.
$$
Then $A=n^{-1}\sum_{j=1}^n(M-\xi(x_j))$ is a mean of i.i.d. centered and
strongly measurable operators on $\mathcal H_\beta$. The space
$\mathcal H_\beta$ is seperable, since for $\beta>0$ the map
$u\mapsto(u,\sqrt\beta\Dop u)$ is an isometry into $\mathcal H\times\mathbb G$,
and $\mathcal H_0=\mathcal H$. Clearly $0\preceq M\preceq I$,
$\operatorname{Tr}(M)=N$, and $\|\xi(x)\|_{\rm op}\le\ell$ for almost all
$x$ by definition of $\ell$. As $\xi(x)$ is rank one operator,
$\xi(x)^2=\|\xi(x)\|_{\rm op}\,\xi(x)$, hence
$$
 \|\xi(x)-M\|_{\rm op}\le2\ell,\qquad
 \mathbb E(\xi(x)-M)^2
 =\mathbb E\xi(x)^2-M^2\preceq\ell M.
$$
If $\ell=0$, then $A=0$ almost surely and there is nothing to prove. Let now
$\ell>0$.

Fix $i$ and condition on $x_i=x$; the other $n-1$ inputs are still i.i.d.
with law $\rho_X$. Seperating the $i$-th term we write
$$
 A=\frac{M-\xi(x)}n+\frac{Z_i}{n},\qquad
 Z_i=\sum_{j\ne i}(M-\xi(x_j)),
$$
where the first term has norm at most $2\ell/n$. For $Z_i$ we want to use
Theorem \ref{thm:operator-bernstein}, but $\|M\|_{\rm op}$ can be small and
then $\operatorname{Tr}(M)/\|M\|_{\rm op}$ is large. Therefore we take a
fixed rank-one orthogonal projection $P$ and $V=(n-1)\ell(M+P)$. Then
$\mathbb E Z_i^2\preceq V$, $(n-1)\ell\le\|V\|_{\rm op}\le2(n-1)\ell$ and
$\operatorname{Tr}(V)/\|V\|_{\rm op}\le N+1$, and by Theorem
\ref{thm:operator-bernstein} with $b=2\ell$ we get
$$
 \mathbb P(\|Z_i\|_{\rm op}>q\mid x_i=x)
 \le8(N+1)\exp\Bigl\{-\frac{q^2}{2(2(n-1)\ell+2\ell q/3)}\Bigr\}
$$
for $q\ge\sqrt{2(n-1)\ell}+2\ell/3$. By \eqref{eq:plain-tail-stability} we
have $n\ge128\ell$, so we can take $q=n/4$, and the exponent is not smaller
then $n/(128\ell)$. Using \eqref{eq:plain-tail-stability} once more,
$$
 \mathbb P(\|Z_i\|_{\rm op}>n/4\mid x_i=x)\le8(N+1)e^{-n/(128\ell)}
 \le2e^{-t}.
$$
On the complement $\|A\|_{\rm op}\le1/4+2\ell/n<1/2$, and
\eqref{eq:plain-conditional-stability} follows. Integrating over $x$ gives
$\mathbb P(G^c)\le2e^{-t}$, and since
$\mathbb E[\mathbf 1_{G^c}h(x_i)]=\int h(x)\,\mathbb P(G^c\mid x_i=x)\,d\rho_X(x)$,
also \eqref{eq:plain-weighted-event}. Finally, on $G$ the Neumann series
gives $\|(I-A)^{-1}\|_{\rm op}\le2$.
\end{proof}

\subsection{Proof of Theorem \ref{thm:pikr}}
\label{app:plain-proof}

\begin{proof}
To simplify the presentation, we write $T=T_\beta$,
$T_{\mathbf x}=T_{\mathbf x,\beta}$, $K_x=K_{\beta,x}$, $N=N_{\lambda,\mu}$,
$\ell=\ell_{\lambda,\mu}$ and $C = T+\lambda I$. We have the following decomposition of the risk:
\begin{equation}\label{eq:pikr-risk-split}
 \mathbb E_u\|\widehat u_{\lambda,\mu}-u\|_{\rho_X}^2
 \le2\|u-u_{\lambda,\mu}\|_{\rho_X}^2
 +2\mathbb E\|\iota_\beta(\widehat u_{\lambda,\mu}-u_{\lambda,\mu})\|_{\rho_X}^2 .
\end{equation}
The first term is bounded by Lemma \ref{lem:biasvar}. To decompose the second term note that
\begin{equation}\label{eq:plain-decomposition}
\begin{aligned}
 \widehat u_{\lambda,\mu}-u_{\lambda,\mu}
 &={(T_{\mathbf x}+\lambda I)}^{-1}\bigl\{(g_{\mathbf z}-g)
 +(T-T_{\mathbf x})u_{\lambda,\mu}\bigr\} \\
 &=C^{-1/2}{(I-A)}^{-1}C^{-1/2}\bigl\{(g_{\mathbf z}-g)
 +(T-T_{\mathbf x})u_{\lambda,\mu}\bigr\},
\end{aligned}
\end{equation}
where $g_{\mathbf z}=\frac1n\sum_{i=1}^n\widetilde y_iK_{x_i},$  $g=\iota_\beta^*u$ and $A=C^{-1/2}(T-T_{\mathbf x})C^{-1/2}$.  Now, taking into account
that $\widetilde y_i=u(x_i)+\varepsilon_i$, we can write
\[
\widehat u_{\lambda,\mu}-u_{\lambda,\mu}
 = C^{-1/2}{(I-A)}^{-1}C^{-1/2} (W_1+W_2),
\]
where 
\[
 W_1 := \frac1n\sum_{i=1}^n\varepsilon_iK_{x_i}, \quad W_2 := \frac1n\sum_{i=1}^n \big(u(x_i) - u_{\lambda,\mu}(x_i)\big)K_{x_i}-\iota_\beta^*(u - u_{\lambda,\mu}).
\]

We consider two events separately:
\begin{equation}\label{eq:pikr-event-split}
  \mathbb E\|\iota_\beta(\widehat u_{\lambda,\mu}-u_{\lambda,\mu})\|_{\rho_X}^2 = \mathbb E[\mathbf 1_G\|\iota_\beta(\widehat u_{\lambda,\mu}-u_{\lambda,\mu})\|_{\rho_X}^2]
  + \mathbb E[\mathbf 1_{G^c}\|\iota_\beta(\widehat u_{\lambda,\mu}-u_{\lambda,\mu})\|_{\rho_X}^2], 
\end{equation}
where $G=\{\|A\|_{\rm op}\le1/2\}$ is the design event of Lemma \ref{lem:plain-stability}.
On $G$, when \eqref{eq:plain-stability-explicit} holds, we have $\|(I-A)^{-1}\|_{\rm op}\le2$, and 
 from \eqref{eq:plain-decomposition}, using
$\|\iota_\beta w\|_{\rho_X}=\|T^{1/2}w\|$ and $\|T^{1/2}C^{-1/2}\|_{\rm op}\le1$, we get
\[
 \|\iota_\beta (\widehat u_{\lambda,\mu} - u_{\lambda,\mu})\|_{\rho_X}^2 \le \|T^{1/2}C^{-1/2}\|_{\rm op}^2 \|(I-A)^{-1}\|_{\rm op}^2\|C^{-1/2}(W_1+W_2)\|^2 \le8(S_1^2+S_1^2),
\]
where $S_1=\|C^{-1/2}W_1\|$ and $S_2=\|C^{-1/2}W_2\|$. Now, if we take the expectation and use the independence of the noise and the sampling error, we get
\begin{align*}
 \mathbb E S_1^2
 &\le \frac{\sigma^2}{n}\int \|C^{-1/2}K_x\|^2\,d\rho_X(x)
 = \frac{\sigma^2}{n}N_{\lambda,\mu}, \\
 \mathbb E S_2^2
 &\le \frac{1}{n}\int |u(x)-u_{\lambda,\mu}(x)|^2
      \|C^{-1/2}K_x\|^2\,d\rho_X(x)
 \le \frac{\ell_{\lambda,\mu}}{n}\|u-u_{\lambda,\mu}\|_{\rho_X}^2.
\end{align*}
This gives us the following bound
\begin{equation}\label{eq:pikr-good-event}
  \mathbb E [\mathbf 1_G  \|\iota_\beta(\widehat u_{\lambda,\mu}-u_{\lambda,\mu})\|_{\rho_X}^2] \le 8\left(\frac{\sigma^2}{n}N_{\lambda,\mu} + \frac{\ell_{\lambda,\mu}}{n}\|u-u_{\lambda,\mu}\|_{\rho_X}^2\right).
\end{equation}

On $G^c$, we use $\|(T_{\mathbf x}+\lambda I)^{-1}\|_{\rm op}\le\lambda^{-1}$ and
$\|\iota_\beta\|_{\rm op}\le1$, which give
\[
 \|\iota_\beta(\widehat u_{\lambda,\mu}-u_{\lambda,\mu})\|_{\rho_X}^2
 \le \frac{2}{\lambda^2}(\|W_1\|^2+\|W_2\|^2).
\]
Since $N\le\operatorname{Tr}(T)/\lambda\le1/\lambda$, we have
$\log(4(N+1))\le2\log(e+\lambda^{-1})\le2\tau_\lambda$. At $t=\tau_\lambda\ge1$,
the sample-size requirement in \eqref{eq:plain-tail-stability} follows from
\eqref{eq:plain-stability-explicit}, since $n\ge2$ and
\[
 128\ell\bigl[\tau_\lambda+\log(4(N+1))\bigr]
 \le384\ell\tau_\lambda\le n.
\]
Lemma \ref{lem:plain-stability} therefore gives
$\mathbb P(G^c\mid x_i=x)\le2e^{-\tau_\lambda}$ for $\rho_X$-almost every $x$.

Conditional on all the inputs, $G^c$ and the kernel vectors are fixed.
The errors remain independent and centered, so
\[
 \mathbb E[\|W_1\|^2\mid x_1,\ldots,x_n]
 \le\frac{\sigma^2}{n^2}\sum_{i=1}^n\|K_{x_i}\|^2.
\]
For each $i$, conditioning on $x_i$ gives
\[
 \mathbb E[\mathbf 1_{G^c}\|K_{x_i}\|^2]
 =\int\mathbb P(G^c\mid x_i=x)\|K_x\|^2\,d\rho_X(x)
 \le 2e^{-\tau_\lambda}\operatorname{Tr}(T).
\]
Hence
\[
 \mathbb E[\mathbf 1_{G^c}\|W_1\|^2]
 \le \frac{2e^{-\tau_\lambda}\sigma^2}{n}\operatorname{Tr}(T)
 \le \frac{2e^{-\tau_\lambda}(1+\lambda)\sigma^2 N}{n},
\]
where the last inequality uses $0\preceq T\preceq I$.
For $W_2$, Jensen's inequality and $\|K_x\|,\|\iota_\beta^*\|_{\rm op}\le1$ give
\[
 \|W_2\|^2\le\frac{2}{n}\sum_i|u(x_i)-u_{\lambda,\mu}(x_i)|^2
 +2\|u-u_{\lambda,\mu}\|_{\rho_X}^2.
\]
Using \eqref{eq:plain-weighted-event} and $\mathbb P(G^c)\le2e^{-\tau_\lambda}$ gives
$\mathbb E[\mathbf 1_{G^c}\|W_2\|^2]\le8e^{-\tau_\lambda}\|u-u_{\lambda,\mu}\|_{\rho_X}^2$.
Consequently,
\begin{equation}\label{eq:pikr-bad-event}
 \mathbb E[\mathbf 1_{G^c}\|\iota_\beta(\widehat u_{\lambda,\mu}-u_{\lambda,\mu})\|_{\rho_X}^2]
 \le \frac{e^{-\tau_\lambda}}{\lambda^2}
 \left(16\|u-u_{\lambda,\mu}\|_{\rho_X}^2
 +4(1+\lambda)\frac{\sigma^2N}{n}\right).
\end{equation}

Substituting \eqref{eq:pikr-good-event} and \eqref{eq:pikr-bad-event} into
\eqref{eq:pikr-event-split} and using \eqref{eq:pikr-risk-split}, we obtain
\begin{align*}
 \mathbb E_u\|\widehat u_{\lambda,\mu}-u\|_{\rho_X}^2
 &\le \left(2+\frac{16\ell}{n}
             +\frac{32e^{-\tau_\lambda}}{\lambda^2}\right)
      \|u-u_{\lambda,\mu}\|_{\rho_X}^2 \\
 &\quad+\left(16+\frac{8(1+\lambda)e^{-\tau_\lambda}}{\lambda^2}\right)
      \frac{\sigma^2N}{n}.
\end{align*}
By \eqref{eq:plain-log-factor} and \eqref{eq:plain-stability-explicit},
\[
 \frac{e^{-\tau_\lambda}}{\lambda^2}\le\frac{1}{32(1+\lambda)},
 \qquad
 \frac{\ell}{n}\le\frac{1}{512},
\]
where the second inequality uses $\tau_\lambda\ge1$. The two coefficients
are therefore at most $4$ and $17$, respectively, which proves
\eqref{eq:thm3}. Corollary \ref{cor:commuting-upper} follows by applying
the bounds in Lemma \ref{lem:biasvar}.
\end{proof}

\subsection{Parameter Choices and Sample-Size Conditions}
\label{app:polynomial-upper}

We first prove Corollary \ref{cor:plain-polynomial}.

\begin{proof}
We use Corollary \ref{cor:commuting-upper}, which aplies since
\eqref{eq:plain-stability} holds by assumption, and bound its bias terms
and the sum, which is $N_{\lambda,\mu}$ by \eqref{eq:plain-dimension}, in
the two cases of \eqref{eq:plain-tuning}. Let $c>0$ be such that
$\mu_j\le c^{-1}j^{-1/s}$ and $\gamma_j\ge cj^{2a/s}$ on $\ker(\Dop)^\perp$,
see \eqref{eq:polyspec}. The $k_0$ terms of $N_{\lambda,\mu}$ which belong
to $\ker\Dop$ are at most one each.

{\em Case $A_R\le A_D$.} Here $\mu=0$ and
$\lambda=\lambda_R=(\sigma^2/(nR^2))^{1/(2r+s)}\le1$, since
$R^2\ge\sigma^2/n$. The bias term is $8R^2\lambda_R^{2r}=8A_R$, and
comparing the sum with an integral (here we need $s<1$) we get
$$
 N_{\lambda_R,0}\le k_0+\sum_{j\ge1}\frac{1}{1+c\lambda_Rj^{1/s}}
 \lesssim k_0+\lambda_R^{-s}.
$$
Since $\lambda_R^{-s}\sigma^2/n=A_R$, the risk is of order
$k_0\sigma^2/n+A_R$.

{\em Case $A_D<A_R$.} Now $\mu=\mu_D=(\sigma^2/(n\delta^2))^{2a/(2a+s)}\le1$
and $\lambda=\lambda_D=\min\{1,((A_D+\sigma^2/n)/R^2)^{1/(2r)}\}$, so that
$R^2\lambda_D^{2r}\le A_D+\sigma^2/n$ and $\mu_D\delta^2=A_D$. Since
$\delta^2\ge\sigma^2/n$, also $A_D\ge\sigma^2/n$, so the bias terms are
$\lesssim A_D$. In $N_{\lambda_D,\mu_D}$ we drop $\lambda_D/\mu_j$ and use
the bound on $\gamma_j$ with $2a/s>1$:
$$
 N_{\lambda_D,\mu_D}\le k_0+\sum_{j\ge1}\frac{1}{1+c\mu_Dj^{2a/s}}
 \lesssim k_0+\mu_D^{-s/(2a)} .
$$
Because $\mu_D^{-s/(2a)}\sigma^2/n=A_D$ we obtain the bound
$k_0\sigma^2/n+A_D$, what proves \eqref{eq:plain-polynomial-rate}.
\end{proof}

\paragraph{Verification of the sample-size condition.}
Let $R$ and $\sigma^2$ be fixed. We check that the tuning
\eqref{eq:plain-tuning} satisfies \eqref{eq:plain-stability} for large $n$,
as claimed after Corollary \ref{cor:plain-polynomial}. Since
$\sigma^2/(nR^2)\le1$, both $\lambda_R$ and, by the truncation at $1$,
$\lambda_D$ are not smaller then $(\sigma^2/(nR^2))^{1/(2r)}$. Hence $\log(e+\lambda^{-1})\lesssim\log n$. Note that
$\ell_{\lambda,\mu}\le1/\lambda$, therefore we have
$$
 \frac{\ell_{\lambda,\mu}\log(e+\lambda^{-1})}{n}
 \lesssim(\log n)\,n^{1/(2r)-1}
$$
uniformly in $\delta^2\ge\sigma^2/n$, and the right hand side tends to zero
if $r>1/2$.

Let now $r=1/2$. For $\lambda=\lambda_R$ we have
$\lambda_R^{-1}\asymp n^{1/(1+s)}$, and the same argument works, since
$(\log n)n^{-s/(1+s)}\to0$. For $(\lambda_D,\mu_D)$ the bound
$\ell\le1/\lambda$ is not enough, and we assume in addition that the
eigenfunctions are uniformly bounded, $\sup_j\|e_j\|_\infty\le B_e$. Then by
\eqref{eq:effdim-joint} we have $\ell_{\lambda_D,\mu_D}\le B_e^2N_{\lambda_D,\mu_D}$,
and with the estimate of the effective dimension from the proof of
Corollary \ref{cor:plain-polynomial} we have
\begin{align*}
 N_{\lambda_D,\mu_D}&\lesssim k_0+\mu_D^{-s/(2a)}
 =k_0+\frac{n}{\sigma^2}A_D\\
 &\stackrel{(*)}{\le} k_0+\frac{n}{\sigma^2}A_R\asymp k_0+n^{s/(1+s)},
\end{align*}
where in $(*)$ we used $A_D<A_R$, and in the last step $r=1/2$. Since
$k_0$ is fixed, we finally get
\[
 \frac{\ell_{\lambda_D,\mu_D}\log(e+\lambda_D^{-1})}{n}
 \lesssim(\log n)\,n^{-1/(1+s)}\to0.
\]

\subsection{Proof for the Periodic Example}
\label{app:periodic-proof}

\begin{proof}
First note that $\mu=h_*-\lambda/c_K\ge0$ for large $n$. Indeed, since
$w\le\sqrt{c_K}R$, by \eqref{eq:periodic-tuning} we have
$h_*\gtrsim n^{-2/3}$ uniformly in $\delta$, while
$\lambda/c_K=\sigma^2/(nR^2)=O(n^{-1})$.

In Example~\ref{ex:derivative} the eigenvalues of $L$ and $\Dop^*\Dop$ at
frequency $k$ are $\mu_k=c_K/(1+(2\pi k)^2)$ and $\gamma_k=(2\pi k)^2$, so
that $\lambda/\mu_k+\mu\gamma_k=\lambda/c_K+h_*\gamma_k$. Let $u_k$ be the
$k$th Fourier coefficient of $u$. By \eqref{eq:plain-bias-commuting} we have
\begin{align*}
 \|u_{\lambda,\mu}-u\|_2^2
 &=\sum_{k\in\mathbb Z}\left(\frac{\lambda/c_K+h_*\gamma_k}
   {1+\lambda/c_K+h_*\gamma_k}\right)^2|u_k|^2\\
 &\stackrel{(A)}{\le}2\left(\frac{\lambda}{c_K}\right)^2\sum_k|u_k|^2
   +2\sum_k\left(\frac{h_*\gamma_k}{1+h_*\gamma_k}\right)^2|u_k|^2\\
 &\stackrel{(B)}{\le}2\left(\frac{\lambda}{c_K}\right)^2\|u\|_2^2
   +\frac{h_*}{2}\|u'\|_2^2
 \stackrel{(C)}{\lesssim}\frac{\sigma^2}{n}+h_*w^2,
\end{align*}
where $(A)$ follows from $(x+y)^2\le2x^2+2y^2$ and since the denominator is
at least $1+h_*\gamma_k$, $(B)$ from $(t/(1+t))^2\le t/4$ for $t\ge0$ and
Parseval's identity, and $(C)$ from $\|u\|_2^2\le c_KR^2$ and
$\|u'\|_2^2\le w^2$. By \eqref{eq:periodic-tuning},
$h_*w^2=\min\{w^2,\,w^{2/3}(\sigma^2/n)^{2/3}\}$.

For the variance term, by \eqref{eq:plain-dimension} and comparison with an
integral we have
\[
 N_{\lambda,\mu}
 =\sum_{k\in\mathbb Z}\frac{1}{1+\lambda/c_K+h_*(2\pi k)^2}
 \le1+2\int_0^\infty\frac{dt}{1+h_*(2\pi t)^2}=1+\frac{1}{2\sqrt{h_*}} .
\]
If $w^2\le\sigma^2/n$, then $h_*=1$, and otherwise
$(\sigma^2/n)h_*^{-1/2}=w^{2/3}(\sigma^2/n)^{2/3}=h_*w^2$. In both cases
the variance term $\sigma^2N_{\lambda,\mu}/n$ is of order
$\sigma^2/n+h_*w^2$.

It remains to verify \eqref{eq:plain-stability}. Since the real Fourier
basis is bounded by $\sqrt2$, as in the case $r=1/2$ above we have
$\ell_{\lambda,\mu}\le2N_{\lambda,\mu}$, and $N_{\lambda,\mu}=O(n^{1/3})$
uniformly in $\delta$, because $h_*\gtrsim n^{-2/3}$. Together with
$\lambda^{-1}=O(n)$ this shows \eqref{eq:plain-stability} for large $n$.
Since $\|u'\|_2\le w$ for every target, Theorem~\ref{thm:pikr} applies with
radius $w$, also for $\delta=\infty$.

For $\delta>0$, the matching lower bound follows from
Corollary~\ref{cor:polynomial} with $r=s=a=1/2$ and
$w\asymp\min\{R,\delta\}$. For $\delta=0$, apply
Theorem~\ref{thm:nullspace} with $k_0=1$. The comparison constants
are uniform in $\delta$.
\end{proof}

\section{Proofs of the Minimax Lower Bounds}
\label{app:lower}

In this appendix, we provide the proofs of the results of Section
\ref{sec:minimax}. Appendix \ref{app:proof-lower-general} is devoted to the
proof of Theorem \ref{thm:general}, which is based on a reduction to the
problem of testing finitely many hypotheses, cf.
\citet[Chapter 2]{tsybakov2009introduction}. In Appendix
\ref{app:commuting-proof}, we evaluate this bound under a common eigenbasis
and prove Corollary \ref{cor:polynomial}. Appendix
\ref{app:proof-nullspace-main} provides the proofs of Theorem
\ref{thm:nullspace} and Corollaries \ref{cor:exact-finite} and
\ref{cor:polynomial-optimality}.

\subsection{Spectral and Testing Ingredients}

The following elementary lemma shows that the infimum in
\eqref{eq:benchmark} and the supremum in \eqref{eq:thm1} differ at most by
the factor $3$.

\begin{lemma} \label{lem:sup-inf}
Let $(\phi_m)_{m\ge1}$ be a nonincreasing sequence with $\phi_m\to0$, and
let $v>0$. Then
$$
\sup_{m\ge1}\min\{mv,\phi_m\}
\ \le\
\inf_{m\ge0}\{mv+\phi_{m+1}\}
\ \le\
3\,\sup_{m\ge1}\min\{mv,\phi_m\} .
$$
\end{lemma}

\begin{proof}
We first prove the left inequality. Let $m\ge1$ and $k\ge0$. If $k\ge m$ we
have $kv+\phi_{k+1}\ge mv\ge\min\{mv,\phi_m\}$. If $k<m$, using the fact
that $\phi$ is nonincreasing we get
$kv+\phi_{k+1}\ge\phi_{k+1}\ge\phi_m\ge\min\{mv,\phi_m\}$. Taking the
infimum over $k$ and then the supremum over $m$ we obtain the left
inequality.

To prove the right inequality, assume first that $\phi_1\le v$. Then
$\inf_k\{kv+\phi_{k+1}\}\le\phi_1 = \min\{v,\phi_1\}\le\sup_{m\ge1}\min\{mv,\phi_m\}$.
Now, let $\phi_1>v$. Since $\phi_m\to0$ and $mv\to\infty$, the index
$m^\star\coloneqq\max\{m\ge1:\phi_m\ge mv\}$ is finite and $m^\star\ge1$.
By the definition of $m^\star$ we have $\phi_{m^\star+1}<(m^\star+1)v$.
Therefore,
$$
\inf_{k\ge0}\{kv+\phi_{k+1}\}\ \le\ m^\star v+\phi_{m^\star+1}
\ <\ (2m^\star+1)v\ \le\ 3m^\star v ,
$$
while $\sup_{m\ge1}\min\{mv,\phi_m\}\ge\min\{m^\star v,\phi_{m^\star}\}=m^\star v$.
\end{proof}

\subsection{Proof of Theorem \ref{thm:general}}
\label{app:proof-lower-general}

\begin{proof}
We use the reduction scheme of \citet[Section 2.2]{tsybakov2009introduction} and denote by $P_f$ the
distribution of the sample $(x_i,\widetilde y_i)_{i=1}^n$ with centered target $f$ and Gaussian noise. 

For hypotheses $f_0,\dots,f_M\in\mathcal F_r(R,\delta)$ with
$\|f_j-f_k\|_{\rho_X}\ge2\Delta$, Markovs inequality gives
$$
 \Rreg(R,\delta)\ge\Delta^2\inf_{\widehat u}\max_jP_{f_j}(\|\widehat u-f_j\|_{\rho_X}\ge\Delta),
$$
so it is enough to bound this probability from below. 

{\em The case $m\ge8$.} By the Varshamov--Gilbert bound
\citep[Lemma 2.9]{tsybakov2009introduction} there are
$\omega_0=0,\omega_1,\dots,\omega_M\in\{0,1\}^m$ with $M\ge2^{m/8}$ and
$\|\omega_j-\omega_k\|_2^2\ge m/8$ for $j\ne k$. Put
$$
 f_j=\varepsilon\sum_{i=1}^m\omega_{j,i}\psi_i,\qquad
 \varepsilon^2=\min\Bigl\{\frac1{mq_m},\frac{\sigma^2\log 2}{64n}\Bigr\}.
$$
Since $q_1\le\dots\le q_m$, we have
$\mathfrak q_{R,\delta}[f_j]\le\varepsilon^2mq_m\le1$, and
$f_j\in\mathcal E_{R,\delta}\subseteq\mathcal F_r(R,\delta)$ by
\eqref{eq:sandwich}. By orthonormality
$\|f_j-f_k\|_{\rho_X}^2=\varepsilon^2\|\omega_j-\omega_k\|_2^2\ge\varepsilon^2m/8$,
so we can take $\Delta^2=\varepsilon^2m/32$. Furthermore
$$
 \KL(P_{f_j},P_{f_0})=\frac{n}{2\sigma^2}\|f_j\|_{\rho_X}^2
 \le\frac{n\varepsilon^2m}{2\sigma^2}
 \le\frac{m\log2}{128}\le\frac1{16}\log M .
$$
By \citet[Theorem 2.5]{tsybakov2009introduction} with $\alpha=1/16$ the
probability above is at least
$\frac{\sqrt M}{1+\sqrt M}\bigl(1-2\alpha-\sqrt{2\alpha/\log M}\bigr)>1/4$,
and therefore
$$
 \Rreg(R,\delta)\ge\frac{\Delta^2}4
 \ge\frac{\log2}{8192}\min\{q_m^{-1},m\sigma^2/n\}.
$$

{\em The case $1\le m\le7$.} Here two hypotheses suffice, 
\[
f_0=0, \quad f_1=\varepsilon_0\psi_1, \quad \text{with} \quad \varepsilon_0^2=\min\{\sigma^2/n,q_1^{-1}\}
\]
Then
$f_1\in\mathcal E_{R,\delta}\subseteq\mathcal F_r(R,\delta)$,
$\|f_1-f_0\|_{\rho_X}=2\Delta$ with $\Delta^2=\varepsilon_0^2/4$, and
$\KL(P_{f_1},P_{f_0})=n\varepsilon_0^2/(2\sigma^2)\le1/2$. The bound for two
hypotheses \citep[Theorem 2.2 and Section 2.2]{tsybakov2009introduction}
gives the probability at least $e^{-1/2}/4$, and
$$
 \Rreg(R,\delta)\ge\frac{e^{-1/2}}{16}\min\{\sigma^2/n,q_1^{-1}\}
 \ge\frac{e^{-1/2}}{112}\min\{m\sigma^2/n,q_m^{-1}\},
$$
where we used $\min\{m\sigma^2/n,q_m^{-1}\}\le7\min\{\sigma^2/n,q_1^{-1}\}$
by $q_m\ge q_1$.

Taking the supremum over $m\ge1$ we get
$\Rreg(R,\delta)\ge\frac{\log2}{8192}\sup_{m\ge1}\min\{m\sigma^2/n,q_m^{-1}\}$,
and Lemma \ref{lem:sup-inf} with $\phi_m=q_m(R,\delta)^{-1}$ gives the claim
with $c=\log2/24576$.
\end{proof}

\subsection{Proof of Corollary \ref{cor:polynomial}}
\label{app:commuting-proof}
\label{app:polynomial-benchmark}

\begin{proof}
Under Assumption \ref{ass:commuting} the operator $Q_{R,\delta}$ is diagonal
in the basis $(e_j)$, with
$$
 q_j=\frac{\mu_j^{-2r}}{R^2}+\frac{\gamma_j}{\delta^2},\qquad
 \frac12\min\Bigl\{R^2\mu_j^{2r},\frac{\delta^2}{\gamma_j}\Bigr\}
 \le q_j^{-1}\le
 \min\Bigl\{R^2\mu_j^{2r},\frac{\delta^2}{\gamma_j}\Bigr\},
$$
where the second relation follows from $\frac12(x+y)\le x\vee y\le x+y$. So,
up to factor two, every coefficient is restricted by the stronger of the two
constrains. Here the $e_j$ are not ordered by the size of $q_j$, and this
order can depend on $R$ and $\delta$. On $\ker\Dop$ we have $\gamma_j=0$ and
only the source bound remains, the same happens for $\delta=\infty$.

We treat $\ker\Dop$ and its orthogonal complement seperately. Let $(q_j^0)$ and
$(q_j^\perp)$ be the increasing eigenvalues of $Q_{R,\delta}$ on $\ker\Dop$
and on $\ker(\Dop)^\perp$. On $\ker\Dop$ we have $q_j^0=b_j/R^2$, so the
infimum \eqref{eq:benchmark} computed with $(q_j^0)$ is $\mathfrak r_n^0(R)$,
and we write $\mathfrak r_n^\perp(R,\delta)$ for the infimum computed with
$(q_j^\perp)$, where reciprocal eigenvalues are put to zero beyond the
dimension of the subspace. The decreasing sequence $(q_j^{-1})$ is obtained
by merging $((q_j^0)^{-1})$ and $((q_j^\perp)^{-1})$, hence $q_j^{-1}$ is
not smaller then both $(q_j^0)^{-1}$ and $(q_j^\perp)^{-1}$, and
$$
 \mathfrak r_n(R,\delta)\ge\max\{\mathfrak r_n^0(R),\mathfrak r_n^\perp(R,\delta)\}
 \ge\tfrac12\bigl(\mathfrak r_n^0(R)+\mathfrak r_n^\perp(R,\delta)\bigr).
$$

Let now compute $\mathfrak r_n^\perp$ in the polynomial case. In the
indexing of \eqref{eq:polyspec} we have
$q_j\asymp d_j=R^{-2}j^{2r/s}+\delta^{-2}j^{2a/s}$, and $d_j$ is increasing,
so after reordering still $q_j^\perp\asymp d_j$ with constants independant of
$R,\delta,n$. Therefor $\mathfrak r_n^\perp$ is of order
$$
 \inf_{m\ge0}\bigl\{m\sigma^2/n+\min\{R^2(m+1)^{-2r/s},\delta^2(m+1)^{-2a/s}\}\bigr\},
$$
and this is the minimum of the two infima of $m\sigma^2/n+R^2(m+1)^{-2r/s}$ and
$m\sigma^2/n+\delta^2(m+1)^{-2a/s}$. If $R^2\ge\sigma^2/n$, the first one is attained in
$m^\star\asymp(nR^2/\sigma^2)^{s/(2r+s)}$ and is of order
$R^{2s/(2r+s)}(\sigma^2/n)^{2r/(2r+s)}$, while for $R^2<\sigma^2/n$ it is attained at $m=0$ and
equal to $R^2$. The second one is the same with $(a,\delta)$ in place of
$(r,R)$, and for $\delta=\infty$ it is not there. Together with Theorem
\ref{thm:general} this gives \eqref{eq:polyrate}, and if $R^2,\delta^2\ge\sigma^2/n$
we can drop the minima with $R^2$ and $\delta^2$, what gives
\eqref{eq:polyrate-clean}.
\end{proof}

\subsection{Proofs of Theorem \ref{thm:nullspace} and Corollaries
\ref{cor:exact-finite} and \ref{cor:polynomial-optimality}}
\label{app:proof-nullspace-main}

\begin{proof} (of Theorem \ref{thm:nullspace}).
If $k_0=0$, then $\mathcal F_r(R,0)=\{0\}$ and both $\Rreg(R,0)$ and
$\mathfrak r_n^0(R)$ are zero. Let now $k_0\ge1$. On $\mathcal Q\cap\ker\Dop$
the physical term vanishes, so $\mathcal F_r(R,0)$ is an ellipsoid with
squared semi-axes $R^2/b_j$. We use the same hypotheses like in the proof of
Theorem \ref{thm:general}, but build them on the first $m$ eigenfunctions of
the source form on $\ker\Dop$ instead of $Q_{R,\delta}$, and get
$$
 \Rreg(R,0)\ge
 \frac{\log2}{8192}\sup_{1\le m\le k_0}
 \min\left\{\frac{m\sigma^2}{n},\frac{R^2}{b_m}\right\}.
$$
By Lemma \ref{lem:sup-inf} with $\phi_m=R^2/b_m$ for $m\le k_0$ and
$\phi_m=0$ for $m>k_0$, the right-hand side is at least
$\frac{\log2}{24576}\,\mathfrak r_n^0(R)$. Since
$\mathcal F_r(R,0)\subseteq\mathcal F_r(R,\delta)$, also
$\Rreg(R,\delta)\ge\Rreg(R,0)$ for every $\delta\ge0$, what proves
\eqref{eq:exact}.

Let now $0<k_0<\infty$ and $R^2/b_{k_0}\ge k_0\sigma^2/n$. For $m<k_0$ the bias
term $R^2/b_{m+1}$ is at least $k_0\sigma^2/n$. For $m\ge k_0$ the variance term is
at least $k_0\sigma^2/n$, and $m=k_0$ gives exactly $k_0\sigma^2/n$, so
$\mathfrak r_n^0(R)=k_0\sigma^2/n$. If $k_0=\infty$ and $b_j\asymp j^{2r/s_0}$, the
last assertion of the theorem follows from the calculation in Appendix
\ref{app:polynomial-benchmark} with $s_0$ instead of $s$.
\end{proof}

\label{app:exact-finite-proof}

\begin{proof} (of Corollary \ref{cor:exact-finite}).
Write $N_0=\ker\Dop$. A dense linear subspace of a finite-dimensional space
is allready the whole space, so Assumption \ref{ass:compat} gives
$\mathcal Q\cap N_0=N_0$, and, as $r\ge1/2$,
$N_0\subseteq\ran(L^r)\subseteq\mathcal H$. We fix a
$L^2(\rho_X)$-orthonormal basis $e_1,\ldots,e_{k_0}$ of $N_0$. Since the
kernel is bounded,
\[
 \kappa_0\coloneqq\mathop{\rm ess\,sup}_{x\sim\rho_X}
       \sum_{j=1}^{k_0}e_j(x)^2
 \le\sum_{j=1}^{k_0}\|e_j\|_{\mathcal H}^2<\infty.
\]
With $e(x)=(e_1(x),\ldots,e_{k_0}(x))^\top$, let
\[
 G_n=\frac1n\sum_{i=1}^n e(x_i)e(x_i)^\top,\qquad
 \mathcal A_n=\{G_n\succeq I_{k_0}/2\}.
\]
We define the estimator by
\[
 \widehat u_0(x)=e(x)^\top\widehat\theta,
\]
where
\[
 \widehat\theta=
 \begin{cases}
 \dfrac{1}{n}G_n^{-1}\displaystyle\sum_{i=1}^n e(x_i)\widetilde y_i,
       &\text{on }\mathcal A_n,\\
 0,&\text{on }\mathcal A_n^c.
 \end{cases}
\]
For $u\in\mathcal F_r(R,0)$, let $\theta$ be its coefficient vector in the
basis $e_1,\ldots,e_{k_0}$. For the upper bound we use the regression model
\eqref{eq:model} with i.i.d. errors independent of the inputs, each with
mean zero and variance at most $\sigma^2$. Thus, on $\mathcal A_n$,
conditional on $x_1,\ldots,x_n$, the estimator $\widehat\theta$ has mean
$\theta$ and covariance matrix bounded above by $(\sigma^2/n)G_n^{-1}$.
By orthonormality,
\[
 \mathbb E_u \left[
       \|\widehat u_0-u\|_{\rho_X}^2\mid x_1,\ldots,x_n\right]
 \le\frac{\sigma^2}{n}\operatorname{Tr}(G_n^{-1})
 \le\frac{2k_0\sigma^2}{n}
 \quad\text{on }\mathcal A_n.
\]
The matrices $e(x_i)e(x_i)^\top$ are independent, positive semidefinite,
bounded by $\kappa_0 I_{k_0}$ and have expectation $I_{k_0}$, so the lower
tail of the matrix Chernoff inequality
\citep[Theorem 5.1.1]{tropp2015introduction} gives
\[
 \mathbb P(\mathcal A_n^c)\le k_0\exp\{-n/(8\kappa_0)\}.
\]
On the event $\mathcal A_n^c$ the squared error is equal to
$\|u\|_{\rho_X}^2\le R^2/b_1$. Alltogether we get the finite sample bound
\begin{equation}\label{eq:exact-finite-upper}
 \sup_{u\in\mathcal F_r(R,0)}
 \mathbb E_u\|\widehat u_0-u\|_{\rho_X}^2
 \le \frac{2k_0\sigma^2}{n}
      +\frac{R^2k_0}{b_1}e^{-n/(8\kappa_0)}.
\end{equation}
For fixed $R,\sigma>0$ and a fixed model, the second term is at most
$k_0\sigma^2/n$ for all sufficiently large $n$. Since the nonbinding
condition \eqref{eq:nonbinding} is also satisfied for large $n$, the
matching lower bound is given by Theorem \ref{thm:nullspace}.
\end{proof}

\label{app:proof-polynomial-optimality}

\begin{proof} (of Corollary \ref{cor:polynomial-optimality}).
The upper bound is given by Corollary \ref{cor:plain-polynomial}. For the
lower bound, note that $k_0<\infty$ by the assumptions of Corollary
\ref{cor:plain-polynomial}. If $k_0>0$, the nonbinding condition
\eqref{eq:nonbinding} is assumed, and Theorem \ref{thm:nullspace} gives
$\mathfrak r_n^0(R)=k_0\sigma^2/n$. If $k_0=0$, then $b_j=\infty$ for all $j$ and
$\mathfrak r_n^0(R)=0=k_0\sigma^2/n$. Inserting this in \eqref{eq:polyrate-clean}
gives the lower bound in \eqref{eq:minimax-polynomial}.
\end{proof}

\section{The Combined Operator}
\label{app:operators}

In this appendix, we prove Lemma \ref{lem:wellposed}, which gives the
operator $Q_{R,\delta}$ used in Section \ref{sec:spectral-lower}.

\begin{lemma} \label{lem:wellposed}
Let Assumptions \ref{ass:design}--\ref{ass:compat} hold, and let $R>0$ and
$\delta\in(0,\infty]$. Then $\mathfrak{q}_{R,\delta}$ is a nonnegative,
densely defined and closed quadratic form, and there is a unique positive
self-adjoint operator $Q_{R,\delta}$ with form domain $\mathcal Q$ for finite
$\delta$ (and $\ran(L^r)$ for $\delta=\infty$) such that
\begin{equation} \label{eq:Q}
 \mathfrak q_{R,\delta}[u]=\|Q_{R,\delta}^{1/2}u\|_{\rho_X}^2,
 \qquad
 Q_{R,\delta}=R^{-2}L^{-2r}+\delta^{-2}\Dop^*\Dop
 \quad\text{in the sense of forms},
\end{equation}
where the physical summand is ommited for $\delta=\infty$. The inverse of
$Q_{R,\delta}$ is compact, so $Q_{R,\delta}$ has an orthonormal
eigenbasis $(\psi_j^{R,\delta})_{j\ge1}$ with eigenvalues
$0<q_1(R,\delta)\le q_2(R,\delta)\le\cdots$ tending to infinty, and
the unit ball of the form has the spectral representation
\begin{equation} \label{eq:ellipsoid-spectral}
 \mathcal E_{R,\delta}
 =\left\{u:\sum_{j\ge1}q_j(R,\delta)
       |\langle u,\psi_j^{R,\delta}\rangle_{\rho_X}|^2\le1\right\}.
\end{equation}
\end{lemma}

\begin{proof}
For $\delta=\infty$ everything is explicit: the operator is just
$R^{-2}L^{-2r}$ with form domain $\ran(L^r)$, and its inverse $R^2L^{2r}$ is
compact. Let now $0<\delta<\infty$. The form
$u\mapsto R^{-2}\|L^{-r}u\|^2_{\rho_X}$ on $\ran(L^r)$ and the form
$u\mapsto\delta^{-2}\|\Dop u\|^2_{\mathbb G}$ on $\dom(\Dop)$ are squared
norms of closed operators, hence nonnegative and closed. By
\citet[Theorem VI.1.31]{kato1995perturbation}, their sum is closed on the
intersection $\mathcal{Q}$ of the two domains, and $\mathcal Q$ is dense by
Assumption \ref{ass:compat}. Applying the representation theorems
\citep[Theorems VI.2.1 and VI.2.23]{kato1995perturbation} we get a unique
positive self-adjoint operator $Q_{R,\delta}$ with form domain
$\mathcal{Q}$ such that
$\mathfrak{q}_{R,\delta}[u]=\|Q_{R,\delta}^{1/2}u\|^2_{\rho_X}$.

To prove that the inverse is compact it is enought to consider the source
term. Indeed, the unit ball for the form norm
$(\|u\|^2_{\rho_X}+\mathfrak{q}_{R,\delta}[u])^{1/2}$ is contained in the
set $\{u:\|L^{-r}u\|_{\rho_X}\le R\}=L^r(\{g:\|g\|_{\rho_X}\le R\})$, which
is relativly compact in $L^2(X,\rho_X)$ since $L^r$ is compact. Thus, the
form domain is compactly embedded in $L^2(X,\rho_X)$. Together with the
inequality $Q_{R,\delta}\succeq R^{-2}\|L\|^{-2r}I>0$, this implies that
the inverse of $Q_{R,\delta}$ is compact, and the existance of the
eigenbasis and the discreteness of the spectrum follow. The representation
\eqref{eq:ellipsoid-spectral} is a direct consequence of the spectral
theorem.
\end{proof}

\vskip 0.2in
\bibliography{sample}

\end{document}